%% file: main.tex
\documentclass[10pt,twocolumn,letterpaper]{article}
\input{preamble}

\newcommand{\papertitle}{PAD-WAM: Predict As Needed in World Action Model}
\title{\papertitle}
\author{%
    \begin{tabular}{@{}c@{}}
        \large Jun Sun\textsuperscript{1,*}, Hao Guo\textsuperscript{1,*},
        Wanjun Cao\textsuperscript{1}, Jiaao Li\textsuperscript{1},
        Yunfeng Wu\textsuperscript{2}, Ning Liu\textsuperscript{3}\\[7pt]
        \large Liang Dong\textsuperscript{4}, Liwei Xu\textsuperscript{5},
        Juncheng Guo\textsuperscript{1}, Hongyin Zhang\textsuperscript{6},
        Shangke Lyu\textsuperscript{1,\textdagger}\\[10pt]
        \textsuperscript{1}\,Nanjing University \qquad
        \textsuperscript{2}\,University of Hong Kong \qquad
        \textsuperscript{3}\,University of Western Australia\\[2pt]
        \textsuperscript{4}\,Carnegie Mellon University \qquad
        \textsuperscript{5}\,Shanghai Jiao Tong University \qquad
        \textsuperscript{6}\,Westlake University
    \end{tabular}%
}
\hypersetup{
    pdftitle={\papertitle},
    pdfauthor={Jun Sun, Hao Guo, Wanjun Cao, Jiaao Li, Yunfeng Wu, Ning Liu,
        Liang Dong, Liwei Xu, Juncheng Guo, Hongyin Zhang, Shangke Lyu}
}

\begin{document}
\maketitle

\begin{strip}
    \centering
    \includegraphics[width=0.95\textwidth,trim=0bp 14bp 0bp 19bp,clip]
        {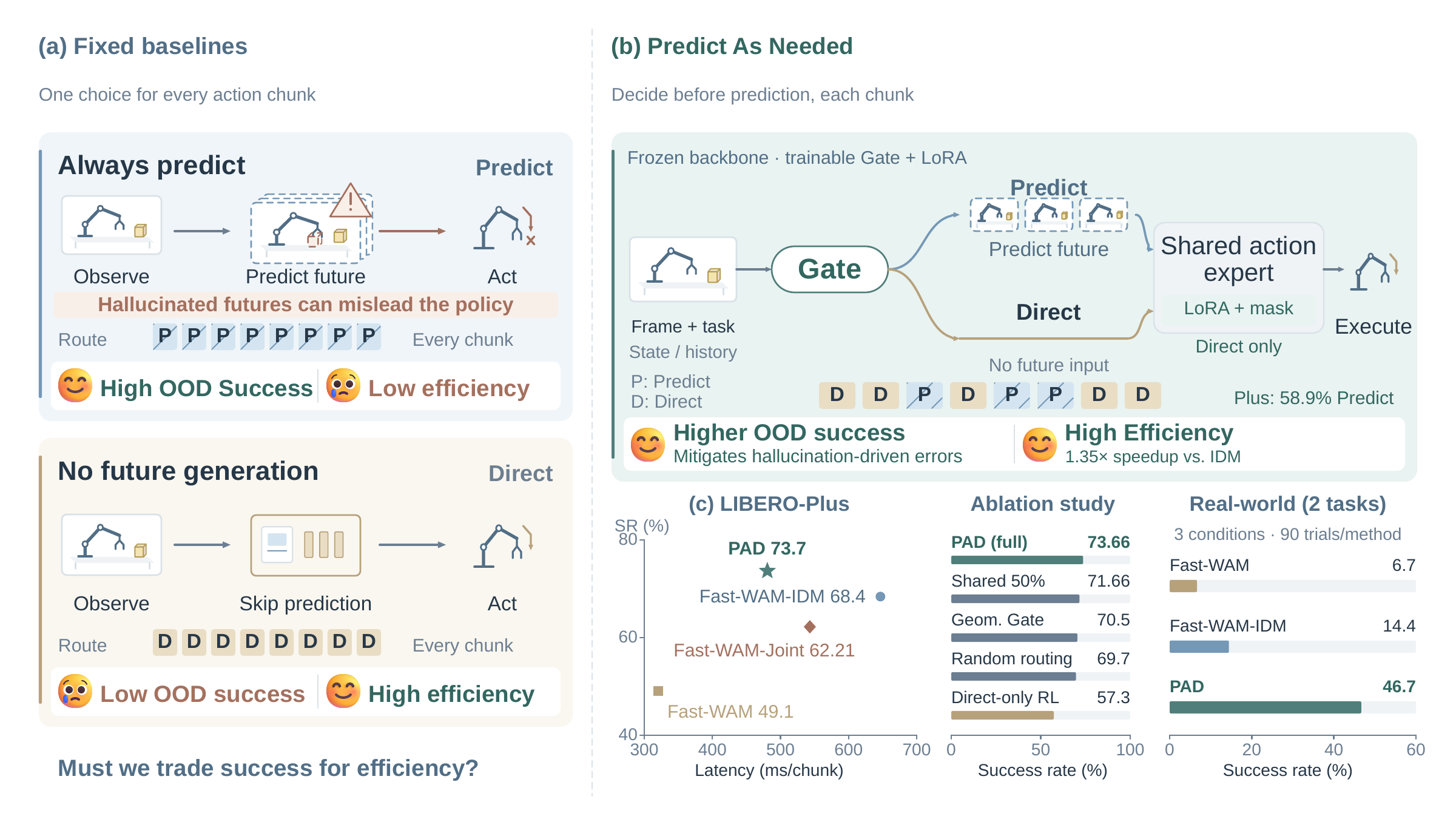}

    \captionsetup{hypcap=false}
    \captionof{figure}{\textbf{Predict As Needed (PAD).}
    \textbf{(a)} Fixed policies always or never predict.
    \textbf{(b)} PAD learns state-dependent routing and direct control.
    \textbf{(c)} LIBERO-Plus success versus separately measured latency
    (RTX 4090, BF16, no compilation), with routing and training comparisons;
    the $1.35\times$ compares PAD with decode-free IDM.
    Real-world success averages the two tasks across three visual conditions
    (Appendix~\ref{app:real_world_settings}).
    Scenes and routing strips are schematic.}
    \label{fig:predict-as-needed-teaser}
    \captionsetup{hypcap=true}
\end{strip}

\begingroup
    \renewcommand{\thefootnote}{\fnsymbol{footnote}}
    \footnotetext[1]{These authors contributed equally to this work.}
    \footnotetext[2]{Corresponding author.}
\endgroup
\enlargethispage{2\baselineskip} 

\input{sec/0_abstract}    
\input{sec/1_intro}

\input{sec/2_related_work}

\begin{figure*}[t]
    \centering
    \includegraphics[width=0.9\linewidth]{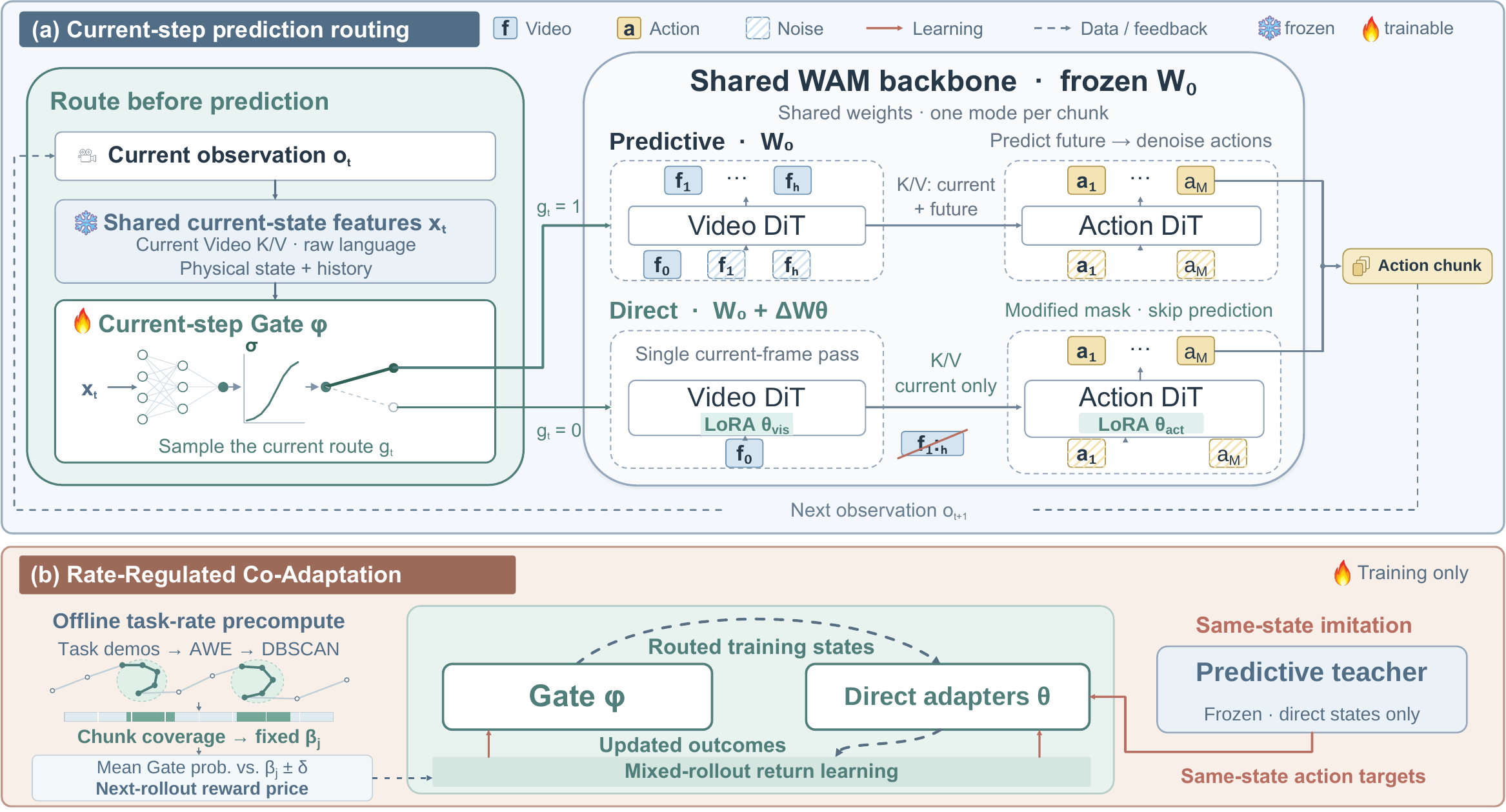}
    \caption{\textbf{PAD overview.}
    \textbf{(a)} The Gate routes before future or action denoising;
    both branches share frozen $W_0$, and only direct control uses visual
    and action LoRA adapters.
    \textbf{(b)} Mixed-policy returns train Gate and adapters;
    same-state targets from frozen predictive branch supervise direct chunks,
    and a training-only price adjusts branch costs toward task rates.
    $a_{1:M}$: action chunk; $\Delta W_\theta$: direct-branch LoRA.}
    \label{fig:method-overview}
\end{figure*}

\input{sec/3_method}
\input{sec/4_experiment}

\input{sec/5_conclusion}

\clearpage

\section*{LLM Usage Statement}
We used ChatGPT (OpenAI) to polish the manuscript text and assist
with writing code. The authors take full responsibility
for the final manuscript, code, and reported results.
{
    \small
    \bibliographystyle{ieeenat_fullname}
    \bibliography{main}
}

\input{sec/X_suppl}
\input{sec/Y_extra_experiments}
\input{sec/Z_real_world}

\end{document}

%% file: preamble.tex
\usepackage[textwidth=6.875in,textheight=8.875in,top=1in,hcentering]{geometry}
\usepackage{times}
\usepackage[T1]{fontenc}
\usepackage[dvipsnames]{xcolor}
\usepackage{colortbl}
\usepackage{graphicx}
\usepackage{booktabs}
\usepackage{tabularx}
\usepackage{amsmath}
\usepackage{amssymb}
\usepackage{float}
\usepackage{algorithm}
\usepackage{algpseudocode}
\usepackage[shortlabels,inline]{enumitem}
\usepackage{multicol}
\usepackage{cuted}
\usepackage{microtype}
\usepackage[format=plain,labelformat=simple,labelsep=period,font=small]{caption}
\usepackage[numbers,sort&compress]{natbib}
\usepackage[hyphens]{url}

\definecolor{linkblue}{rgb}{0.21,0.49,0.74}
\usepackage[pagebackref,breaklinks,colorlinks,allcolors=linkblue]{hyperref}
\makeatletter
\renewcommand{\@maketitle}{%
    \begin{center}
        {\LARGE\bfseries \@title\par}
        \vspace{12pt}
        \@author
    \end{center}%
}
\renewcommand{\@seccntformat}[1]{\csname the#1\endcsname.\nobreakspace}
\renewcommand{\section}{\@startsection{section}{1}{\z@}%
    {-10pt plus -2pt minus -2pt}{7pt}{\normalfont\large\bfseries}}
\renewcommand{\subsection}{\@startsection{subsection}{2}{\z@}%
    {-8pt plus -2pt minus -2pt}{5pt}{\normalfont\fontsize{11}{13}\selectfont\bfseries}}
\renewcommand{\subsubsection}{\@startsection{subsubsection}{3}{\z@}%
    {-6pt plus -2pt minus -2pt}{3pt}{\normalfont\normalsize\bfseries}}
\renewcommand{\paragraph}{\@startsection{paragraph}{4}{\z@}%
    {3pt}{-1em}{\normalfont\normalsize\bfseries}}
\makeatother

\renewenvironment{abstract}{%
    \centerline{\large\bfseries Abstract}%
    \vspace*{12pt}\noindent\itshape\ignorespaces
}{\par}

\setlist[itemize]{noitemsep,leftmargin=*,topsep=0em}
\setlist[enumerate]{noitemsep,leftmargin=*,topsep=0em}

%% file: sec/0_abstract.tex
\begin{abstract}

In World-Action Models (WAMs), action generation is typically coupled with future prediction. However, it remains unclear whether every prediction benefits action generation. Future generation, especially future video generation, is computationally expensive and can introduce misleading information into control when prediction accuracy is limited. More essentially, if a policy can selectively invoke predictions when they are most informative, much like human decision-making, it is more likely to capture task-relevant information while avoiding unnecessary computation. To this end, we introduce Predict As Needed (PAD), which jointly learns when to predict and how to act within a shared WAM. A lightweight gating module uses current-state features to route between a frozen predictive branch and a direct branch equipped with trainable visual and action adapters, prior to future or action denoising. The gate and adapters are trained from shared returns on mixed-policy trajectories, with online action distillation from the predictive branch supporting direct control. 
On LIBERO-Plus, PAD achieves 73.7\% success versus 68.4\% for always-predict
Fast-WAM-IDM, only invoking prediction on 58.9\% of executed action chunks, leading to  a $1.35\times$ inference speedup over Fast-WAM-IDM.
Across two long-horizon real-world precise manipulation tasks, PAD achieves 46.7\% average success including unseen tests, exceeding Fast-WAM-IDM by 32.3 percentage points. These results support jointly adapting prediction allocation and direct
control for efficient, robust manipulation.

\end{abstract}

%% file: sec/1_intro.tex
\section{Introduction}
\label{sec:intro}

World-action models (WAMs) offer a promising approach to robotic manipulation
by coupling action generation with predictive modeling of scene dynamics
\citep{motus_2025,dreamzero_2026,lingbot_va_2026}.
Future-conditioned action generation brings temporal and physical structure
learned from video into robot control. However, explicitly generating future
context through iterative video denoising adds substantial computation,
creating a tension between predictive capability and efficient closed-loop
execution \citep{fast_wam_2026}.

Recent WAMs reduce this overhead by retaining video modeling during
training while enabling action-only inference
\citep{fast_wam_2026,gigaworld_policy_2026}, showing that useful world
representations can support control without explicit future generation at
every chunk. Yet prediction is not uniformly dispensable: future-aware
context can improve manipulation under distribution shift
\citep{faster_wam_future_2026}, and removing it throughout an episode may
forgo useful guidance when the current observation alone is insufficient
for the learned direct policy. Nor is prediction uniformly safe: under
visual shifts, predicted object configurations or interaction states may be
inaccurate, introducing misleading conditions for action generation
\citep{gigaworld_policy_2026}.
Efficient control should therefore retain access to prediction while deciding,
per control state, when its benefits justify invocation.
We therefore ask: \emph{when should a WAM predict, and
how should it act when prediction is skipped?}

Adaptive computation has precedents in WAMs
\citep{sants_2026,adawam_2026,harmowam_2026}, but these designs schedule
computation under reward, annotation, or stage signals external to the
routing--control loop.
The closest precedents co-train a scheduler with its policy
\citep{when_to_plan_2026,d3p_2025}, but pair separately trained fast and slow
controllers or planning-based switching.
We focus on the coupled allocation problem inside one shared WAM:
routing decides which states the direct policy must handle, and the direct
policy's competence decides whether skipping prediction pays off, so both
must be trained on the trajectories they produce together, rather than on
task stages or annotations fixed in advance.

We propose \emph{Predict As Needed} (\textbf{PAD}), which jointly learns
prediction invocation and direct control within a shared WAM
(Figure~\ref{fig:method-overview}).
A frozen predictive branch generates future video to condition actions; a
direct branch generates actions from the current observation, instruction,
and proprioception without future generation, adapted through
branch-specific LoRA adapters on the video and action DiTs.
A lightweight Gate reads frozen current-frame features together with task
and physical-state context and selects the route before either future or
action denoising, so only the selected branch generates the executed action
chunk, after which control resumes from a new observation.

Starting from behavior-cloned direct adapters, PAD jointly trains the Gate
and both adapters with reinforcement learning on fresh routed rollouts.
Mixed-policy returns guide their adaptation, while the frozen predictive
policy supplies dense action targets at direct-control states
alongside sparse task rewards.
To guide prediction usage, we use trajectory geometry as a coarse proxy
for varying control demands~\citep{awe2023,sail2025}.
The benefit of prediction also depends on the evolving direct policy.
We therefore aggregate geometric cues into task-specific rate priors
rather than use them as routing labels.
A per-task rate controller adjusts relative branch penalties toward these priors,
while the Gate learns when to invoke prediction from mixed-policy returns.
These action targets and the rate controller are used only during training.

We evaluate PAD on LIBERO for in-distribution control, LIBERO-Plus for
out-of-distribution (OOD) generalization, and two real-world
manipulation tasks.
PAD achieves 98.2\% success on LIBERO and 73.7\% on LIBERO-Plus, versus
68.4\% for always-predict Fast-WAM-IDM and 49.1\% for direct Fast-WAM,
while invoking prediction on 58.9\% of executed chunks.
In an uncompiled benchmark, it is $1.35\times$ faster than Fast-WAM-IDM
without video decoding.
Across two real-world tasks and three visual conditions, PAD achieves
46.7\% success, 32.3 points above Fast-WAM-IDM
(Section~\ref{sec:real_world}).

Our contributions are threefold:
\begin{itemize}[
    leftmargin=1.2em,
    labelsep=0.45em,
    itemsep=0pt,
    parsep=0pt,
    topsep=0.4em,
    partopsep=0pt
]
    \item We propose PAD, a WAM with selective prediction capabilities, where predictive information is generated and integrated into action generation only when necessary. This flexible framework significantly reduces computational overhead during inference and accelerates action generation.
    
    \item We incorporate a prediction selection mechanism into the training stage via RL. This empowers the model to effectively identify key anchors for prediction and prioritize more informative states during action generation, thereby enhancing generalization capability.

    \item We evaluate PAD on LIBERO, LIBERO-Plus, and two real-world tasks, demonstrating significant performance improvements and superior generalization over baselines.
\end{itemize}

%% file: sec/2_related_work.tex
\section{Related Work}
\label{sec:related}

\paragraph{World-action models and the role of future context.}
World-action models couple visual dynamics with robot control through
joint video--action prediction or future-conditioned action generation
\citep{dreamzero_2026,motus_2025,lingbot_va_2026}.
Fast-WAM retains video co-training while bypassing explicit future prediction
at inference, whereas GigaWorld-Policy makes action decoding independent of
future-video generation \citep{fast_wam_2026,gigaworld_policy_2026}.
Faster-WAM retains future-aware representations without fully
reconstructing future video \citep{faster_wam_future_2026}.
At the same time, inaccurate generated futures can introduce errors into
action decoding \citep{gigaworld_policy_2026}.
Together, these studies distinguish learning from video, using future-aware
context, and explicitly generating futures.
PAD retains predictive and direct branches within a shared WAM and learns
when to invoke prediction, treating its control value as state-dependent.

\paragraph{Efficient and adaptive WAM inference and controller learning.}
Recent systems reduce WAM latency by rescheduling or reusing world-model
computation: AHA-WAM amortizes video context across chunks,
GlanceWAM moves sparse lookahead generation off the control path, and
RIFT constructs future-conditioning caches without iterative rollout
\citep{aha_wam_2026,glancewam_2026,rift_2026}; other designs use shallow
action modules or cross-chunk caching
\citep{faster_wam_dot_2026,c3ache_2026}.
Closer to our setting, SANTS learns state-dependent video-denoising
schedules from demonstration-based action-quality rewards and computation
penalties with the policy frozen \citep{sants_2026};
AdaWAM uses task-transition and fine-manipulation annotations to learn when
to activate textual or visual reasoning \citep{adawam_2026};
HarmoWAM uses stage-supervised gating to coordinate action experts that
consume world-model latents or predicted frames \citep{harmowam_2026}.
Outside WAMs, D3P jointly optimizes a denoising adaptor and a diffusion policy
with RL \citep{d3p_2025},
EMS learns an RL switcher between separately trained fast and slow VLA
policies \citep{ems_2026}, and \emph{When to Plan} selects planning from
reactive-policy uncertainty \citep{when_to_plan_2026}.
These systems adapt computation under reward or annotation signals; PAD
instead learns both the route and the direct policy from the returns of
the trajectories they jointly induce, with the predictive controller frozen.

%% file: sec/3_method.tex
\section{Method}
\label{sec:method}

PAD learns when to invoke future prediction and how to act
without it (Figure~\ref{fig:method-overview}).
At each action-chunk boundary, a Gate selects predictive
or direct control within a shared world-action model
(Section~\ref{sec:current_routing}).
Demonstration-derived task priors regulate aggregate prediction usage
(Section~\ref{sec:prediction_rate_regulation}),
while mixed-policy returns train the Gate and direct-policy adapters
(Section~\ref{sec:gate_action_learning}).

\subsection{Pre-Prediction Adaptive Control}
\label{sec:current_routing}

\paragraph{Predictive and direct branches.}
PAD builds on Fast-WAM-IDM~\citep{fast_wam_2026}, the inverse-dynamics
(IDM) variant of Fast-WAM: a video diffusion transformer (DiT) first
denoises future video, and an action DiT then denoises actions while
attending to the video DiT's attention keys and values (K/V).
We denote its frozen pretrained weights by $W_0$
(Appendix~\ref{app:prelim}).
Both branches of PAD receive the current images, task instruction, and
proprioception, denoted by $o_t$, where $t$ indexes chunk boundaries;
each generates $M$ actions $\mathbf a_t$.
The \emph{predictive branch} is $W_0$ unchanged.
The \emph{direct branch} follows Fast-WAM's action-only inference:
it encodes only the current frame and denoises no future video.
To adapt it to the missing future context, we add low-rank adaptation
(LoRA) adapters~\citep{lora2021},
$\theta=(\theta_{\mathrm{vis}},\theta_{\mathrm{act}})$, to the video and
action DiTs.
They are initialized by offline behavior cloning (BC;
Appendix~\ref{app:initialization}) and are active only in the direct
branch.

\paragraph{Routing before prediction.}
Generating a future to decide whether prediction is useful would
already incur its cost.
The Gate therefore reads only features of $o_t$ and of recent
proprioception that are available before either future or action
denoising:
\begin{equation}
    x_t=\bigl(\mathrm{KV}_t^{\mathrm{cur}},\boldsymbol{\ell}_t,\
              s_t,\ s_{t-H:t-1}\bigr).
    \label{eq:gate_inputs}
\end{equation}
Here, $\mathrm{KV}_t^{\mathrm{cur}}$ are the K/V of the current-frame
tokens in the video DiT under $W_0$, of which the Gate reads layers
14--19; $\boldsymbol{\ell}_t$ are the instruction's text embeddings; $s_t$ is
the normalized proprioception; and $s_{t-H:t-1}$ are the states at the
$H=4$ preceding chunk boundaries.
The Gate, with parameters $\phi$, maps these detached features to a logit
$\mathrm{Gate}_\phi(x_t)$ (Appendix~\ref{app:gate}).

The Gate samples the route $g_t\sim\mu_\phi(\cdot\mid x_t)$, with
training-time exploration weight $\varepsilon_g$:
\begin{equation}
\begin{aligned}
    p_t&=(1-\varepsilon_g)\,\sigma(\mathrm{Gate}_\phi(x_t))
          +\varepsilon_g/2,\\
    \mu_\phi(g_t\mid x_t)&=p_t^{g_t}(1-p_t)^{1-g_t},
          \quad g_t\in\{0,1\}.
\end{aligned}
    \label{eq:behavior_gate}
\end{equation}
Here, $\sigma$ is the sigmoid function and $p_t$ is the probability of
selecting prediction; $g_t=1$ selects the predictive branch and $g_t=0$
the direct branch.
Deployment retains stochastic routing with $\varepsilon_g=0$.

\paragraph{Action policy.}
The branches differ in the visual K/V that the action DiT attends to.
The predictive branch generates future frames with the frozen video DiT
and adds their K/V, $\mathrm{KV}_t^{\mathrm{fut}}$, to
$\mathrm{KV}_t^{\mathrm{cur}}$.
The direct branch uses no future K/V and recomputes the current-frame
K/V with the visual adapter, giving
$\mathrm{KV}_{t,\theta_{\mathrm{vis}}}^{\mathrm{cur}}$.
Conditioned on the route $g_t$, the action policy is
\begin{equation}
\begin{aligned}
    &\pi_\theta(\mathbf a_t\mid o_t,g_t)\\
    &\ =
    \begin{cases}
        \mathbb E_{\mathrm{KV}_t^{\mathrm{fut}}}
        \bigl[\mathrm{Act}_{W_0}(\mathbf a_t\mid
        \mathrm{KV}_t^{\mathrm{cur}},\mathrm{KV}_t^{\mathrm{fut}})\bigr],
        & g_t=1,\\[4pt]
        \mathrm{Act}_{W_0,\theta_{\mathrm{act}}}(\mathbf a_t\mid
        \mathrm{KV}_{t,\theta_{\mathrm{vis}}}^{\mathrm{cur}}),
        & g_t=0.
    \end{cases}
\end{aligned}
    \label{eq:routed_policy}
\end{equation}
Here, $\mathrm{Act}_{W_0}$ is the distribution of the action sequence
denoised by the frozen action DiT under the given K/V, and
$\mathrm{Act}_{W_0,\theta_{\mathrm{act}}}$ adds the action adapter;
both also condition on $\boldsymbol{\ell}_t$ and $s_t$, omitted for brevity.
The expectation is over the video-denoising noise, whereas the direct
K/V are deterministic given $o_t$.
We call the two cases the predictive policy $\pi_{\mathrm P}$ and the
direct policy $\pi_{\mathrm D,\theta}$.
Both use ODE action denoising at deployment
(Appendix~\ref{app:deployment}).

\subsection{Task-Specific Prediction-Rate Regulation}
\label{sec:prediction_rate_regulation}

\paragraph{Estimating state importance from demonstrations.}
States along a manipulation trajectory differ in their importance
to task success.
We use offline demonstrations to estimate the proportion of important
states in each task, and use this estimate to guide how much predictive
computation is allocated during reinforcement learning.
The geometry of demonstrated motion provides an importance cue.


For each demonstration $d$, Automatic Waypoint Extraction
(AWE)~\citep{awe2023} selects a sparse sequence of end-effector waypoints
under a fixed trajectory-reconstruction tolerance, retaining gripper
transitions; following Speed Adaptation for Imitation Learning
(SAIL)~\citep{sail2025}, we cluster the waypoint positions with density-based
clustering (DBSCAN) and treat the resulting dense groups as a geometric
proxy for important task segments.
We map the clustered non-noise waypoints back to the original trajectory:
each waypoint marks the action that reaches it, and two temporally
consecutive non-noise waypoints also mark every action between them.
The union of the marked actions forms the important segments
$\mathcal G_d$.
Appendix~\ref{app:geometry} gives the detailed settings.

To convert these segments into a prediction-rate target, we partition
demonstration $d$ into $N_d$ nonempty execution chunks of at most $E$
actions, matching the interval between routing decisions.
Let $\mathcal I_{d,n}$ denote the time interval of chunk $n$.
We compute its covered fraction $q_{d,n}$ and average these fractions
over all demonstrations $\mathcal T_j$ of task $j$:
\begin{equation}
\begin{aligned}
    q_{d,n}&=\frac{|\mathcal I_{d,n}\cap\mathcal G_d|}
                  {|\mathcal I_{d,n}|},\\
    \beta_j&=
    \frac{\sum_{d\in\mathcal T_j}\sum_{n=1}^{N_d}q_{d,n}}
         {\sum_{d\in\mathcal T_j}N_d}.
\end{aligned}
    \label{eq:task_target}
\end{equation}
Here, $|\cdot|$ measures duration, so a shorter final chunk uses its
actual duration and still contributes one routing decision.
We use $\beta_j$ as the task target rate, fixed throughout training.
It expresses a prior on \emph{how often} task $j$ should predict:
tasks with a larger share of geometrically intricate motion are
assumed to benefit from more prediction.
We do not assume that prediction helps on the marked chunks themselves:
the segments provide no labels for individual Gate decisions, and the
Gate learns \emph{where} to predict from mixed-policy returns.

\paragraph{Regulating prediction usage through rewards.}
We steer each task toward $\beta_j$ through the reward.
Rollout $k$, the $k$-th round of data collection, uses a fixed signed
price $c_{j,k}$ per task, starting at zero.
It is charged to predictive chunks when positive and to direct chunks
when negative, giving the branch cost $C_{j,k}$ and training reward
$\widetilde r_t$:
\begin{equation}
\begin{aligned}
    C_{j,k}(g_t)
    &=g_t\max(c_{j,k},0)+(1-g_t)\max(-c_{j,k},0),\\
    \widetilde r_t
    &=r_t^{\mathrm{env}}-C_{j(t),k}(g_t).
\end{aligned}
    \label{eq:routing_reward}
\end{equation}
Here, $j(t)$ is the task of chunk $t$, and
$r_t^{\mathrm{env}}\in\{0,1\}$ is the sparse success reward: it is $1$
only for the chunk in which the task is first completed, so prices are
in units of one task success.
After the rollout, each price is updated from the task's
\emph{behavior rate} $\rho_{j,k}$, the mean of $p_t$ over the task's
chunks in rollout $k$:
\begin{equation}
\begin{aligned}
    e_{j,k}&=\rho_{j,k}-\operatorname{clip}
            (\rho_{j,k},\beta_j-\delta,\beta_j+\delta),\\
    \Delta_{j,k}&=\operatorname{clip}\bigl(\eta_c e_{j,k}
      -\mathbf 1[e_{j,k}c_{j,k}<0]\,c_{j,k},\,\pm\Delta_c\bigr),\\
    c_{j,k+1}&=\operatorname{clip}\bigl(c_{j,k}+\Delta_{j,k},\,
      \pm c_{\max}\bigr).
\end{aligned}
    \label{eq:price_update}
\end{equation}
Here, $\delta$ is the target-band half-width, $\eta_c$ the update step
size, and $\Delta_c$ and $c_{\max}$ the update and price limits.
The indicator term counteracts an existing price whose sign opposes
the current error
(Appendix~\ref{app:controller}).

\subsection{Gate and Action Policy Learning}
\label{sec:gate_action_learning}

\paragraph{Rollouts and returns.}
PAD is trained by on-policy interaction: each \emph{iteration} collects one
fresh mixed-policy \emph{rollout} and then makes one update pass over its
chunks (rollout configuration in Appendix~\ref{app:experiment_settings}).
At each chunk, the Gate samples $g_t$ (Eq.~\eqref{eq:behavior_gate}), the
selected branch samples $\mathbf a_t$ (Eq.~\eqref{eq:routed_policy}), and
the environment executes up to $E$ actions and returns $\widetilde r_t$
(Eq.~\eqref{eq:routing_reward}).
At the prices of rollout $k$, Gate and direct policy are trained
to maximize the expected discounted return
\begin{equation}
    G_t=\sum_{t'=t}^{T-1}\gamma^{\,t'-t}\,\widetilde r_{t'},
    \label{eq:chunk_return}
\end{equation}
where $T$ is the number of chunks in the episode and $\gamma$ is the
per-chunk discount factor.

\paragraph{Credit assignment on mixed trajectories.}
We train the Gate and the direct policy with shared advantages from
fresh trajectories collected by the mixed policy
$(\mu_\phi,\pi_\theta)$.
A training-only critic $V_\psi(o_t)$, a value head with parameters
$\psi$ on a frozen $\pi_{0.5}$ image--language
encoder~\citep{pi052025}, estimates
$\mathbb E[G_t]$ under this mixed policy.
Using $\widetilde r_t$ and $V_\psi$, we compute chunk-level
generalized advantage estimates (GAE)~\citep{gae2015} for each sampled
route--action pair.
GAE continues across branch switches, so a direct action can receive
credit for enabling later success under predictive control.
We normalize these estimates jointly over chunks from both
branches to obtain $\widehat A_t$.
The predictive policy remains frozen.
Appendix~\ref{app:optimization} specifies value estimation,
episode-boundary handling, and bootstrapping.

\setcounter{topnumber}{1}

\input{tables/libero_plus}
\input{tables/libero_original}

\paragraph{Gate and direct-policy optimization.}
We use separate clipped proximal policy optimization (PPO)
losses~\citep{ppo2017}, $\mathcal L_{\mathrm G}(\phi)$ and
$\mathcal L_{\mathrm D}(\theta)$, with the shared advantages
$\widehat A_t$.
The Gate is updated from sampled routing decisions in both
predictive and direct chunks, indexed by $\mathcal D$.
The direct policy is updated only from direct chunks,
indexed by $\mathcal D_{\mathrm D}=\{t\in\mathcal D:g_t=0\}$.
Gate PPO uses the sampled route probabilities.
Direct PPO follows the Flow-SDE formulation of \citet{pirl2025},
with single-step stochasticity as in VAMPO~\citep{vampo}: during
training, one ODE denoising step of each direct chunk is replaced by a
Gaussian step, whose likelihood defines the policy ratio.
The ratios are clipped independently; Appendix~\ref{app:optimization}
gives their definitions and the PPO losses.

\paragraph{Online distillation from the predictive policy.}
For each direct chunk $t\in\mathcal D_{\mathrm D}$, the frozen predictive
policy generates a full $M$-action target from the same $o_t$.
An action flow-matching loss
$\mathcal L_{\mathrm{dist}}(\theta)$~\citep{flowmatching2022}
trains both direct adapters on these unexecuted targets
(Appendix~\ref{app:online_bc}).
Unlike the offline BC initialization, these targets come from the
predictive policy at states visited online.

\paragraph{Policy objectives and training procedure.}
The Gate and the direct policy minimize, respectively,
\begin{equation}
\begin{aligned}
    \mathcal L_{\mathrm{gate}}(\phi)
    ={}&\mathcal L_{\mathrm G}(\phi)\\
       &-\lambda_{\mathrm H}\mathbb E_{t\in\mathcal D}
       \mathcal H\!\left(\sigma(\mathrm{Gate}_\phi(x_t))\right),
\end{aligned}
    \label{eq:gate_objective}
\end{equation}
\begin{equation}
    \mathcal L_{\mathrm{action}}(\theta)
    =\mathcal L_{\mathrm D}(\theta)
     +\lambda_{\mathrm{dist}}\mathcal L_{\mathrm{dist}}(\theta).
    \label{eq:action_objective}
\end{equation}
Here, $\mathcal H$ is Bernoulli entropy before exploration mixing.
The coefficients $\lambda_{\mathrm H}$ and $\lambda_{\mathrm{dist}}$
weight entropy and online distillation, respectively.
The critic minimizes $\mathcal L_V(\psi)$, a clipped Huber regression
onto GAE return targets from both branches.
Training starts with critic-only warm-up under random routing and zero
prices; each iteration then collects a rollout at the current prices,
forms rewards and advantages, updates the prices for the next rollout
(Eq.~\eqref{eq:price_update}), and updates $\phi$, $\theta$, and $\psi$
(Algorithm~\ref{alg:pad}).
The shared backbone remains frozen; the distillation targets, the critic,
and the rate controller are used only during training.
Appendix~\ref{app:experiment_settings} and \ref{app:controller} give the settings.

%% file: tables/libero_plus.tex
\begin{table*}[t]
    \centering
    \caption{\textbf{LIBERO-Plus success rates (\%) across seven distribution shifts.}
    P.T. denotes embodied pretraining of the deployed policy.
    Red parentheses give PAD's gains over Fast-WAM-IDM in percentage points.
    Bold/underline mark the highest/second-highest averages.}
    \label{tab:plus_perturbations}
    \small
    \setlength{\tabcolsep}{3pt}
    \newcommand{\padgain}[1]{{\footnotesize\textcolor[HTML]{B22222}{(+#1)}}}
    \newcommand{\metrichead}[1]{\multicolumn{1}{c}{\makebox[0pt]{#1}}}
    \begin{tabularx}{\textwidth}{>{\raggedright\arraybackslash}X>{\hspace{3pt}}c<{\hspace{3pt}}*{8}{rl}}
        \toprule
        Method & P.T. & \metrichead{Camera} &
        & \metrichead{Robot} & & \metrichead{Lang.} &
        & \metrichead{Light} & & \metrichead{Backg.} &
        & \metrichead{Noise} & & \metrichead{Layout} &
        & \metrichead{Avg.} & \\
        \midrule
        UniVLA~\citep{univla2025} & $\checkmark$
        & 1.8 & & 46.2 & & 69.6 & & 69.0 & & 81.0 & & 21.2 & & 31.9 & & 42.9 & \\
        OpenVLA-OFT~\citep{openvla_oft2025} & $\checkmark$
        & 56.4 & & 31.9 & & 79.5 & & 88.7 & & 93.3 & & 75.8 & & 74.2 & & 69.6 & \\
        $\pi_0$~\citep{pi02024} & $\checkmark$
        & 13.8 & & 6.0 & & 58.8 & & 85.0 & & 81.4 & & 79.0 & & 68.9 & & 53.6 & \\
        $\pi_0$-Fast~\citep{fast2025} & $\checkmark$
        & 65.1 & & 21.6 & & 61.0 & & 73.2 & & 73.2 & & 74.4 & & 68.8 & & 61.6 & \\
        WorldVLA~\citep{worldvla2025} & $\times$
        & 0.1 & & 27.9 & & 41.6 & & 43.7 & & 17.1 & & 10.9 & & 38.0 & & 25.0 & \\
        Faster-WAM~\citep{faster_wam_future_2026} & $\times$
        & 53.8 & & 71.6 & & 94.7 & & 96.3 & & 61.3 & & 63.6 & & 79.1 & & \underline{73.6} & \\
        ST-WAM~\citep{st_wam_2026} & $\times$
        & 55.4 & & 60.1 & & 79.3 & & 93.0 & & 74.2 & & 79.5 & & 74.3 & & 72.8 & \\
        Robust-WAM$^\dagger$~\citep{robust_wam_2026} & $\times$
        & 28.7 & & 43.4 & & 73.6 & & 90.2 & & 62.6 & & 56.8 & & 67.8 & & 58.9 & \\
        \midrule
        Fast-WAM~\citep{fast_wam_2026} & $\times$
        & 18.8 & & 45.7 & & 70.1 & & 83.2 & & 45.7 & & 29.8 & & 62.7 & & 49.1 & \\
        Fast-WAM-IDM & $\times$
        & 39.9 & & 73.5 & & 91.1 & & 87.7 & & 57.2 & & 53.7 & & 79.3 & & 68.4 & \\
        \rowcolor{black!6}
        \textbf{PAD (Ours)} & $\times$
        & 46.1 & \padgain{6.2} & 80.3 & \padgain{6.8}
        & 93.4 & \padgain{2.3} & 93.8 & \padgain{6.1}
        & 64.4 & \padgain{7.2} & 59.9 & \padgain{6.2}
        & 81.8 & \padgain{2.6} & \textbf{73.7} & \padgain{5.2} \\
        \bottomrule
    \end{tabularx}
    \par\vspace{2pt}
    {\raggedright\footnotesize $^\dagger$Robust-WAM uses the Fast-WAM backbone.\par}
\end{table*}

%% file: tables/libero_original.tex
\begin{table}[t]
    \centering
    \caption{\textbf{LIBERO success rates (\%) across four task suites.}
    P.T. denotes embodied pretraining of the deployed policy;
    bold/underline mark the highest/second-highest averages.}
    \label{tab:libero_comparison}
    \small
    \setlength{\tabcolsep}{2pt}
    \begin{tabularx}{\columnwidth}{lc*{5}{>{\raggedleft\arraybackslash}X}}
        \toprule
        Method & P.T. & Spa. & Obj. & Goa. & Lon. & Avg. \\
        \midrule
        WorldVLA~\citep{worldvla2025} & $\times$
        & 87.6 & 96.2 & 83.4 & 60.0 & 81.8 \\
        $\pi_{0.5}$~\citep{pi052025} & $\checkmark$
        & 98.8 & 98.2 & 98.0 & 92.4 & 96.9 \\
        Motus~\citep{motus_2025} & $\checkmark$
        & 96.8 & 99.8 & 96.6 & 97.6 & 97.7 \\
        OA-WAM~\citep{oa_wam_2026} & $\checkmark$
        & 98.9 & 99.0 & 97.4 & 95.9 & 97.8 \\
        Robust-WAM$^\dagger$~\citep{robust_wam_2026} & $\times$
        & -- & -- & -- & -- & 97.9 \\
        OneWM~\citep{onewm_2026} & $\times$
        & 96.6 & 98.6 & 96.8 & 87.8 & 95.0 \\
        \midrule
        Fast-WAM~\citep{fast_wam_2026} & $\times$
        & 98.2 & 100.0 & 97.0 & 95.2 & 97.6 \\
        Fast-WAM-IDM~\citep{fast_wam_2026} & $\times$
        & 98.8 & 97.8 & 97.8 & 97.6 & \underline{98.0} \\
        \rowcolor{black!6}
        \textbf{PAD (Ours)} & $\times$
        & 99.0 & 99.0 & 99.2 & 95.6 & \textbf{98.2} \\
        \bottomrule
    \end{tabularx}
    \par\vspace{2pt}
    {\raggedright\footnotesize $^\dagger$Fast-WAM backbone; -- indicates unreported results.\par}
\end{table}

%% file: sec/4_experiment.tex
\section{Experiments}
\label{sec:experiments}

\subsection{Experimental Setup}
\label{sec:experimental_setup}

\paragraph{Benchmarks.}
We evaluate PAD on LIBERO~\citep{libero2023} and the full
LIBERO-Plus benchmark~\citep{liberoplus2025}, training one policy per
LIBERO suite and evaluating the same trained policy on both benchmarks.
LIBERO-Plus tests robustness through visual, language, and physical
perturbations, including changes in camera viewpoint, lighting,
instructions, and object layout.

\paragraph{Implementation details.}
PAD builds on the frozen Fast-WAM-IDM checkpoint $W_0$.
Our main baselines are Fast-WAM, which never predicts (direct), and
Fast-WAM-IDM, which always predicts (IDM for short), alongside
published VLA and WAM methods.
We report prediction usage as the \emph{executed prediction rate}: the
fraction of executed chunks routed to the predictive branch.
Detailed training and evaluation settings are in
Appendix~\ref{app:implementation}, shared hyperparameters in
Table~\ref{tab:method_settings}, and result sources in
Appendix~\ref{app:experiment_settings}.

\paragraph{Behavioral analysis.}
We record separate diagnostic rollouts for the 1,048 LIBERO-Plus cases
in which PAD succeeded and IDM failed in Table~\ref{tab:plus_perturbations},
logging dual-camera observations, decoded future predictions, end-effector
poses, and routing decisions for all three methods
(Appendix~\ref{app:behavior_protocol}).
The behavioral and routing analyses characterize this selected subset
rather than the full benchmark distribution; aggregate success rates and
episode lengths use the full 10,030-episode evaluations.

\subsection{Performance}
\label{sec:performance}

\paragraph{In-distribution performance on LIBERO.}
As shown in Table~\ref{tab:libero_comparison}, PAD achieves an overall
success rate of 98.2\% across the four LIBERO suites.
Compared with direct Fast-WAM and always-predict Fast-WAM-IDM,
our method improves the reported average success rate by 0.6 and
0.2 percentage points, respectively.
PAD attains the highest reported average among the listed methods,
maintaining high in-distribution success with selective prediction.

\setlength{\textfloatsep}{6pt plus 2pt minus 2pt}
\begin{figure}[t]
    \centering
    \includegraphics[width=\columnwidth,trim=0bp 5.5bp 0bp 8.5bp,clip]
        {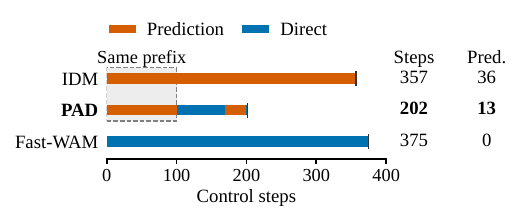}
    \caption{\textbf{Successful drawer placement.}
    Dashed box: first 100 actions shared by IDM and PAD.
    Pred.: predictive calls.}
    \label{fig:policy_continuation}
\end{figure}

\begin{figure*}[t]
    \centering
    \includegraphics[width=0.9\textwidth]{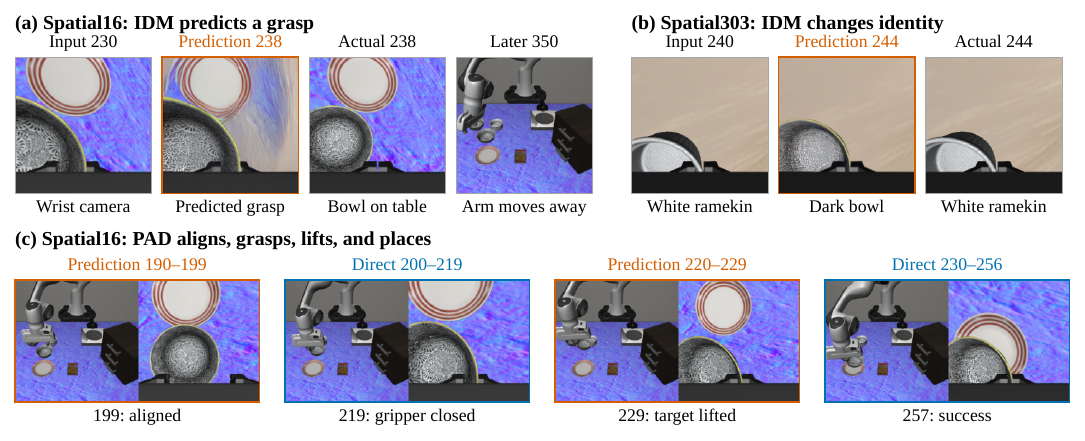}
    \caption{\textbf{Prediction errors and mixed execution.}
    (a) Under a background shift, IDM predicts a grasp that has not occurred.
    (b) Following a wrong grasp under a robot-initial-state shift,
    IDM depicts the held distractor as the target bowl.
    (c) PAD completes (a) through predictive alignment,
    direct grasping, predictive lifting, and direct placement.
    In (c), image pairs show fixed/wrist views; upper/lower labels give
    branch intervals/observation steps.
    Full views and reconstructions appear in Figure~\ref{fig:future_errors_full}.}
    \label{fig:future_errors}
\end{figure*}

\paragraph{Performance on LIBERO-Plus.}
As shown in Table~\ref{tab:plus_perturbations}, PAD achieves
73.7\% success on LIBERO-Plus, exceeding direct Fast-WAM and
always-predict Fast-WAM-IDM by 24.6 and 5.2 percentage points,
respectively.
PAD has higher success than IDM across all four suites
and all seven perturbation categories.
In particular, PAD improves success under background, lighting,
and camera changes by 7.2, 6.1, and 6.2 points, respectively.
These results show the performance of selective prediction under
the visual shifts discussed in Section~\ref{sec:intro}, with the
training and evaluation settings in Appendix~\ref{app:experiment_settings}.
PAD also surpasses the reported overall success of ST-WAM
(72.8\%)~\citep{st_wam_2026} and Fast-WAM-based Robust-WAM
(58.9\%)~\citep{robust_wam_2026}, which use DINOv3 for semantic
modeling and training-time representation alignment, respectively.
PAD's actor uses the WAM's existing representations to learn
prediction invocation and direct control, without an additional
encoder for semantic alignment at inference.

\subsection{Efficiency}
\label{sec:efficiency}

\paragraph{Inference latency.}
PAD lowers inference cost by deciding whether to predict before future
denoising; the Gate learns this choice from task returns and prediction
costs through RL, so direct chunks skip future generation while predictive
chunks retain future-conditioned action inference.
On matched observations (Table~\ref{tab:inference_latency};
Appendix~\ref{app:latency_benchmark}), timed on one RTX 4090 with BF16
and no compilation, PAD's mean observation-to-action latency is
480.71\,ms per chunk versus 646.76\,ms for always-predict Fast-WAM-IDM
without video decoding---a $1.35\times$ speedup.
On the same observations, PAD is also 11.5\% faster than Fast-WAM-Joint
(543.13\,ms) while achieving higher LIBERO-Plus success
(73.7\% vs 62.2\%), and compared with direct Fast-WAM (320.44\,ms)
it incurs 50.0\% higher latency for 24.6 points of success.
Appendix~\ref{app:latency_benchmark} details timing protocol
and both IDM paths.

\paragraph{Completion length.}
Across all 10,030 LIBERO-Plus episodes, including successes and failures,
PAD uses 2.99\% fewer control steps than IDM, and direct Fast-WAM uses
28.39\% more steps than PAD.
Control-step accounting is separate from per-chunk latency.

Figure~\ref{fig:policy_continuation} gives the step-level view: after an
identical 100-action predictive prefix, PAD uses direct control for
grasping and local adjustment, then resumes prediction for transport,
finishing in 202 steps with 13 predictive calls versus 357 steps and
36 calls for IDM; IDM remains near the grasping region for longer.
Figure~\ref{fig:policy_continuation_full} in
Appendix~\ref{app:additional_routing} shows the corresponding end-effector
trajectories and executed route intervals.
\setcounter{topnumber}{2}
\setlength{\textfloatsep}{6pt plus 2pt minus 2pt}

\subsection{Qualitative Analysis under Distribution Shift}
\label{sec:prediction_errors}

Figure~\ref{fig:future_errors} presents two prediction discrepancies from the
logged LIBERO-Plus diagnostic trajectories (Appendix~\ref{app:behavior_protocol})
and the corresponding PAD behavior.
    
\paragraph{Hallucinated grasp under visual shift.}
With a changed background texture, IDM's wrist-camera prediction depicts
the target bowl already held by the gripper, although the actual observation
shows it still on the table (Figure~\ref{fig:future_errors}(a)); execution
proceeds as if the grasp had succeeded, the arm moves away, and the task fails.
PAD instead aligns through prediction, switches to direct control for the
grasp, and completes lifting and placement through predictive and direct
control, respectively (Figure~\ref{fig:future_errors}(c)).

\paragraph{Hallucinated object identity.}
After an initial wrong grasp, IDM predicts a future in which the held
distractor resembles the target bowl (Figure~\ref{fig:future_errors}(b));
execution commits to the wrong object and places it incorrectly.
PAD's mixed policy instead grasps the instructed bowl and places it correctly.

Direct Fast-WAM also fails both cases, showing that removing prediction
throughout execution is insufficient here. Step-level traces are in
Appendix~\ref{app:prediction_execution}.

\begin{figure*}[t]
    \centering
    \includegraphics[width=0.95\textwidth]{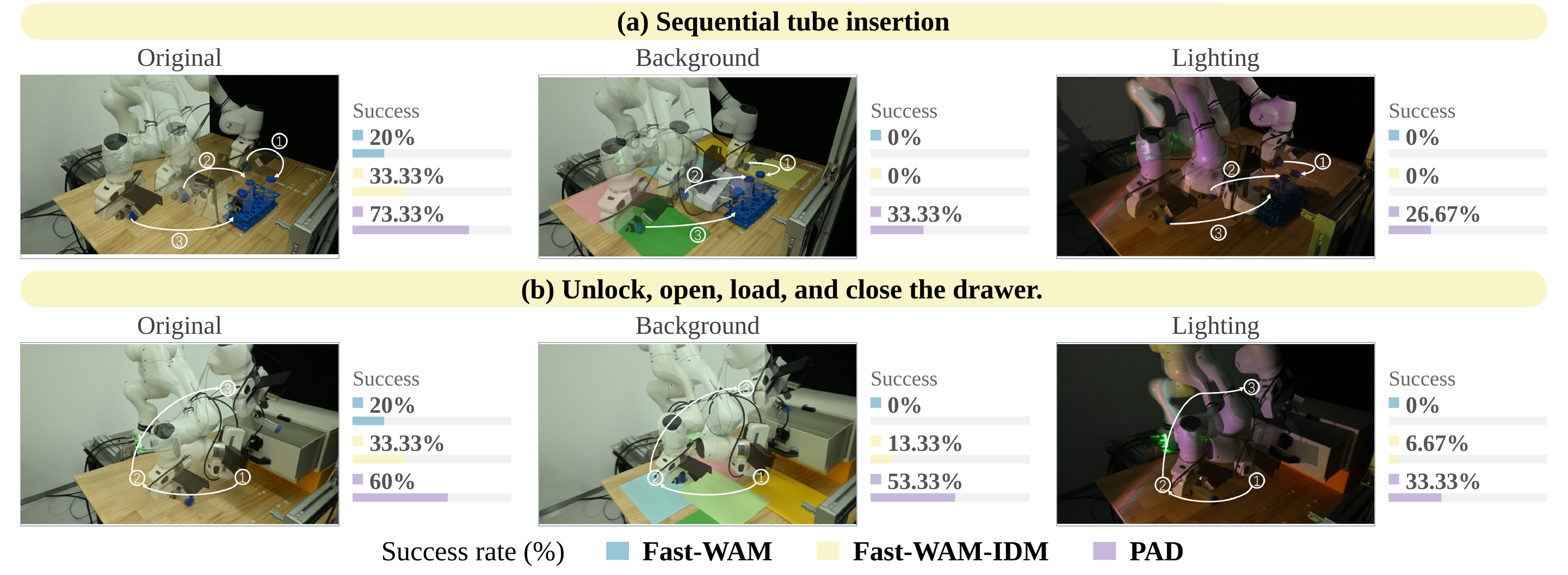}
    \caption{\textbf{Real-world tasks and success.}
    (a) Tube insertion (success: $\geq2$ tubes);
    (b) drawer manipulation (success: all four stages).
    Each method has 15 trials per condition.
    Appendix~\ref{app:real_world_settings} gives the experimental protocol
    and partial-completion scores.}
    \label{fig:real_world}
\end{figure*}

\begin{table}[t]
    \centering
    \caption{\textbf{Training and routing comparisons on LIBERO-Plus.}
    SR and Pred. denote success and executed prediction rates (\%).
    $\Delta\mathrm{SR}=\mathrm{SR}_{\mathrm{variant}}-\mathrm{SR}_{\mathrm{PAD}}$,
    in percentage points. Shared-target policies come from earlier runs
    (Appendix~\ref{app:uniform_target_comparison}).}
    \label{tab:ablation}
    \small
    \setlength{\tabcolsep}{3pt}
    \begin{tabularx}{\columnwidth}{>{\raggedright\arraybackslash}Xrrr}
        \toprule
        Variant & SR$\uparrow$ & $\Delta$SR & Pred.$\downarrow$ \\
        \midrule
        \rowcolor{black!6}
        \textbf{PAD (full)} & \textbf{73.7} & -- & 58.9 \\
        \midrule
        \multicolumn{4}{l}{\textit{Training configurations}} \\
        Shared 50\% target & 71.7 & \textcolor[HTML]{1B6B50}{-2.0} & 54.0 \\
        Direct-only RL & 57.3 & \textcolor[HTML]{1B6B50}{-16.4} & 0.0 \\
        \midrule
        \multicolumn{4}{l}{\textit{Routing with fixed PAD action policies}} \\
        Geometry-supervised Gate & 70.5 & \textcolor[HTML]{1B6B50}{-3.2} & 75.3 \\
        Matched random routing & 69.7 & \textcolor[HTML]{1B6B50}{-4.0} & 60.1 \\
        \bottomrule
    \end{tabularx}
\end{table}

\subsection{Ablation Study}
\label{sec:ablation}

Table~\ref{tab:ablation} compares training configurations and
fixed-policy routing controls on LIBERO-Plus, reporting success,
prediction usage, and success-rate differences relative to PAD.

\paragraph{Direct-only reinforcement learning.}
This baseline starts from the same BC initialization and trains both
direct LoRA adapters with PPO.
PAD's 16.4-point advantage supports learning direct control within
mixed execution, where predictive guidance and distillation targets
complement direct-policy adaptation.

\paragraph{Shared and task-specific rate targets.}
Our earlier mixed policies use a shared 50\% prediction-rate target
within each suite, retaining learned routing, direct-policy adaptation,
and online distillation.
PAD improves success across all four suites, by 2.0 points overall.
Prediction usage changes differently across suites:
on Goal, success rises by 2.1 points while prediction usage falls by
8.6 points (Table~\ref{tab:uniform_target_suites}).

\paragraph{State-dependent routing.}
Both routing controls hold PAD's trained predictive and direct
policies fixed.
Following AdaWAM's annotation-supervised routing
approach~\citep{adawam_2026}, the geometry-supervised control trains
the same Gate architecture with binary cross-entropy to predict
whether a demonstration chunk starts inside a geometric segment;
matched random routing samples independent Bernoulli decisions at
PAD's empirical per-task executed prediction rates from the same
evaluation (Appendix~\ref{app:supervised_gate}).
PAD achieves higher success than both controls while reducing prediction
usage by 16.4 and 1.2 points, respectively.
At these fixed action-policy weights, the RL-trained Gate allocates
prediction more effectively, because returns tie routing to downstream
execution, whereas geometric labels describe demonstration
salience and random routing ignores the current state.

\subsection{Real-World Experiments}
\label{sec:real_world}

\begin{figure}[tb]
    \centering
    \includegraphics[width=0.85\columnwidth]{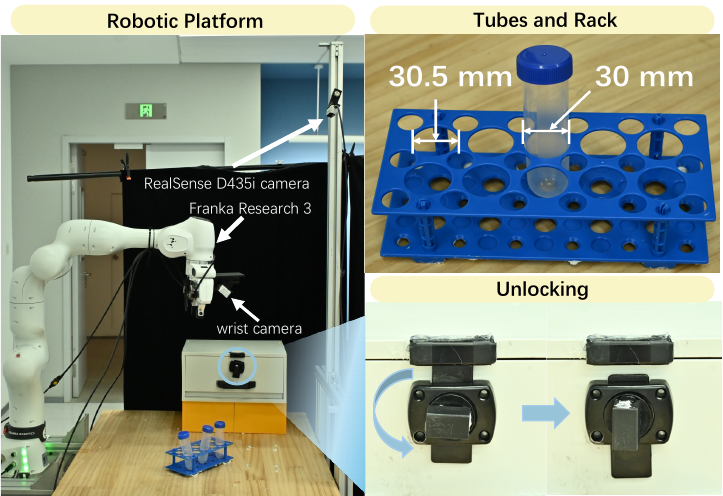}
    \caption{\textbf{Real-world platform and tasks setup.}}
    \label{fig:real_world_setup}
\end{figure}

\paragraph{Experimental settings.}
Experiments use a Franka arm with wrist and third-person RealSense cameras
(Figure~\ref{fig:real_world_setup}).
Task 1 requires inserting 50\,mL tubes into a rack randomly located at 3 different positions with only 0.5--1.0\,mm position error tolerance. Task 2 asks the robot to rotate a locking knob by
$90^\circ$ first and then open drawer, place tube inside, and close it sequentially. Task 1 insertion success requires at least two consecutive completed insertions and task 2 drawer success requires all four stages.


All methods use the same task-specific demonstrations for behavior
cloning: 300 for insertion and 100 for drawer manipulation.
PAD additionally receives 60 PPO training epoches per task.
Each policy call executes 32 actions at 10\,Hz.
We evaluate the original setting, colored-tabletop background changes,
and RGB lighting changes with the room lights off.
The visual changes occur only at test time, with each task's PAD
checkpoint fixed across conditions.
Each method has five trials at each of three positions per task
and condition.
Operators terminate unrecoverable or persistently stuck episodes. Details are in Appendix~\ref{app:real_world_settings}.

\paragraph{Sequential tube insertion.}
In the original setting, PAD inserts at least two tubes in 11/15 trials (73.3\%), versus 5/15 for IDM (33.3\%)
and 3/15 for Fast-WAM (20.0\%).
With the background change, PAD inserts the first tube in 14/15 trials and the second in 5/15 (33.3\%).
Under altered lighting, these counts are 10/15 and 4/15 (26.7\%).
IDM inserts the first tube in 9/15 and 6/15 trials, respectively, and never inserts the second.
Fast-WAM inserts no tubes in either setting.
PAD's largest drops occur at the second insertion (40.0 and 46.7 percentage points, respectively).
It completes all three insertions in 5/15 original, 0/15 background, and 2/15 lighting trials
(Table~\ref{tab:real_world_insertion_shift}).

\paragraph{Drawer manipulation.}
In the original setting, PAD completes the drawer sequence in 60.0\% of trials, versus 33.3\% for IDM and 20.0\% for Fast-WAM.
PAD unlocks the drawer in 15/15 trials under both visual changes, up from 14/15.
With the background change, PAD also opens the drawer in all 15 trials and completes the sequence
in 8/15 (53.3\%), 40.0 percentage points above IDM's 13.3\%.
Under altered lighting, PAD's placement rate falls by 6.7 percentage points from the original
setting, while its closure rate falls by 26.7 points to 33.3\% (Table~\ref{tab:real_world_drawer_shift}).
IDM completes the sequence in 6.7\% of trials under altered lighting, and Fast-WAM never completes it under either change.



%% file: sec/5_conclusion.tex
\section{Conclusion}
\label{sec:conclusion}

Our findings show that more future prediction does not necessarily yield
better robotic control: jointly adapting when to invoke prediction and how
to act without it improves both efficiency and out-of-distribution
robustness, with allocation depending on the current state and the evolving
direct-control capability. Extending PAD to additional embodiments and
broader manipulation domains is a natural next step.

%% file: sec/X_suppl.tex
\clearpage
\appendix
\twocolumn[{%
    \centering
    {\Large\bfseries \papertitle\par}
    \vspace{0.5em}
    {\Large Supplementary Material\par}
    \vspace{1em}
}]

\section{Implementation Details}
\label{app:implementation}

This appendix specifies the feature paths, geometric targets, feedback,
optimization, and experimental settings used by PAD.
Table~\ref{tab:method_settings} collects the shared settings.

\begin{table}[!ht]
    \centering
    \small
    \caption{\textbf{Shared method settings.}
    Both actor losses and the value loss have unit weight.
    The LoRA scale denotes $\alpha$; both adapters use rank
    128 and $\alpha=128$.}
    \label{tab:method_settings}
    \begin{tabular*}{\linewidth}{@{\extracolsep{\fill}}lr@{}}
        \toprule
        Setting & Value \\
        \midrule
        Generated / executed actions $(M,E)$ & $(32,10)$ \\
        Proprioceptive history $H$ & 4 chunks \\
        Visual / action LoRA rank and scale & $128/128$ \\
        LoRA dropout & 0 \\
        Gate hidden width / visual queries & $256/4$ \\
        Joint-training exploration $\varepsilon_g$ & 0.1 \\
        Action denoising steps & 10 \\
        Flow-SDE noise coefficient & 0.5 \\
        Discount / GAE parameter & $0.99/0.95$ \\
        PPO clipping threshold $\epsilon$ & 0.2 \\
        Value clipping / Huber threshold & $0.2/10$ \\
        Online distillation weight $\lambda_{\mathrm{dist}}$ & 0.2 \\
        Gate entropy weight $\lambda_{\mathrm H}$ & 0.01 \\
        Target-band half-width $\delta$ & 0.03 \\
        Price step size $\eta_c$ & 0.0025 \\
        Price limits $\Delta_c\,/\,c_{\max}$ & $0.005/0.1$ \\
        \bottomrule
    \end{tabular*}
\end{table}

\subsection{Fast-WAM Variants and PAD's Two Branches}
\label{app:prelim}

Fast-WAM~\citep{fast_wam_2026} couples a video diffusion transformer
(video DiT) with an action DiT; in every layer, action tokens attend to
the video DiT's self-attention keys and values (K/V).
Its authors compare three separately trained variants.
\emph{Fast-WAM} generates no future at test time: the current frame
passes through the video DiT once, and actions are denoised from its K/V.
\emph{Fast-WAM-Joint} denoises future video and actions together.
\emph{Fast-WAM-IDM} first denoises future video and then denoises actions
conditioned on it, in the manner of an inverse dynamics model (IDM).
$W_0$ is a Fast-WAM-IDM checkpoint that we trained on LIBERO with the
official Fast-WAM code; PAD and the Fast-WAM-IDM row of
Table~\ref{tab:plus_perturbations} use this same checkpoint.

In the predictive branch, the video DiT denoises a nine-frame clip, i.e.,
the current frame $f_0$ and $h=8$ predicted frames spaced four actions
apart, in ten steps from Gaussian noise; the VAE represents the clip as
three latent frames, one current and two predicted.
One further pass over the completed clip caches the K/V of all its
tokens, and the action DiT attends to all of them:
$\mathrm{KV}_t^{\mathrm{cur}}$ from the current frame and
$\mathrm{KV}_t^{\mathrm{fut}}$ from the predicted frames.
The video DiT's attention mask prevents current-frame tokens from
attending to predicted-frame tokens, so $\mathrm{KV}_t^{\mathrm{cur}}$
does not depend on the generated future and equals the K/V that the
Gate reads.
In the direct branch, the video DiT processes the current frame alone
with the visual adapter $\theta_{\mathrm{vis}}$ enabled, and the action
DiT, with $\theta_{\mathrm{act}}$ enabled, attends only to the resulting
$\mathrm{KV}_{t,\theta_{\mathrm{vis}}}^{\mathrm{cur}}$.
Both branches also condition on the text embeddings and proprioception.
Algorithm~\ref{alg:pad} summarizes training.

\begin{algorithm}[t]
\caption{PAD training for one suite}
\label{alg:pad}
\small
\algrenewcommand\algorithmicindent{1.15em}
\begin{algorithmic}[1]
\Require frozen $W_0$; BC-initialized adapters $\theta$; Gate $\phi$;
  value head $\psi$; task targets $\{\beta_j\}$
\State $c_{j,0}\gets0$ for all tasks $j$
\For{iteration $k=0,1,\dots$}
  \For{each of the 84 episodes, each chunk $t$}
    \State sample $g_t\sim\mu_\phi(\cdot\mid x_t)$
           \Comment{warm-up: $\varepsilon_g=1$}
    \If{$g_t=1$}
      \State $\mathbf a_t\sim\pi_{\mathrm P}(\cdot\mid o_t)$
    \Else
      \State $\mathbf a_t\sim\pi_{\mathrm D,\theta}(\cdot\mid o_t)$,
             one Flow-SDE step
      \State store target
             $\mathbf a_t^{\mathrm P}\sim\pi_{\mathrm P}(\cdot\mid o_t)$
    \EndIf
    \State execute $E$ actions; store
           $\widetilde r_t=r_t^{\mathrm{env}}-C_{j(t),k}(g_t)$
  \EndFor
  \State advantages $\widehat A_t$, return targets $\widehat G_t\gets$
         GAE with $V_\psi$
  \If{$k$ is a warm-up iteration}
    \State update $\psi$ on $\mathcal L_V$;\ \ $c_{j,k+1}\gets0$
  \Else
    \State $c_{j,k+1}\gets$ Eq.~\eqref{eq:price_update} for all $j$
    \State update $\phi$ on $\mathcal L_{\mathrm{gate}}$,
           $\theta$ on $\mathcal L_{\mathrm{action}}$,
           $\psi$ on $\mathcal L_V$
  \EndIf
\EndFor
\end{algorithmic}
\end{algorithm}

\subsection{Training and Evaluation Settings}
\label{app:experiment_settings}

\paragraph{Benchmark evaluation and result sources.}
PAD's LIBERO average pools 2,000 episodes (500 per suite).
For LIBERO-Plus, Fast-WAM-IDM and PAD category rates pool episodes
across the four suites, and Avg. pools all 10,030 episodes.
Their percentage-point differences are computed from unrounded rates.
In Table~\ref{tab:plus_perturbations}, Robust-WAM and ST-WAM results
come from their original reports~\citep{robust_wam_2026,st_wam_2026};
other published baseline results follow \citet{faster_wam_future_2026}.
For Table~\ref{tab:libero_comparison}, WorldVLA ($512\times512$),
OA-WAM, OneWM, and Robust-WAM use their original reports;
$\pi_{0.5}$, Motus, and both Fast-WAM variants use results reported
by \citet{fast_wam_2026}.
Published averages retain their source values.

\paragraph{Suite-specific training.}
Each suite is trained independently with seed 42 and 84 rollout
environments, starting from the same offline behavior-cloning checkpoint.
Long uses 10 critic-only warm-up iterations and initial Gate, adapter,
and value-head learning rates of $3\times10^{-5}$, $10^{-5}$,
and $10^{-4}$.
The other suites use 20 warm-up iterations and rates of
$1.5\times10^{-5}$, $5\times10^{-6}$, and $10^{-4}$.
All runs use a cosine learning-rate schedule with a 200-iteration horizon.

\paragraph{Inference-latency benchmark.}
\label{app:latency_benchmark}
All five inference configurations in Table~\ref{tab:inference_latency}
each use a single RTX 4090, batch size one, bfloat16 (BF16)
precision, and uncompiled inference.
Each configuration processes the same 416 fresh observations from
42 PAD trajectories across Spatial, Object, Goal, and Long over
three passes, giving 1,248 timed calls per configuration after warm-up.
The suites contribute 108, 100, 108, and 100 observations from
11, 10, 11, and 10 trajectories, respectively.
Task variants are sampled uniformly without replacement within each
base task, cycling through the ten base tasks per suite.
Inputs contain two $224\times224$ camera views.
Each call generates 32 actions and returns the first 10 for execution,
using 10-step ODE denoising and, when prediction is used, a nine-frame
clip (the current frame and eight predicted frames).
Timing spans CPU-resident observations to executable CPU-resident actions,
with CUDA synchronization around each call. It includes observation
processing, device transfers, shared feature extraction, Gate computation
for PAD, branch inference, and action postprocessing.
Instruction embeddings are cached; model loading,
warm-up, text encoding, environment stepping, and distributed rollout
overhead are excluded.
PAD uses the corresponding suite's checkpoint and learned Gate,
with an executed prediction rate of 63.2\% over the timed calls,
and merges its LoRA adapters into deployment weights.
We measure Fast-WAM-IDM both without video decoding, matching PAD's
action-return path, and with the full public path, including VAE
decoding and PIL image conversion.
The primary comparison uses the decode-free IDM path:
$646.76/480.71\approx1.345$, or a $1.35\times$ speedup.
Relative latency reduction is $1-480.71/646.76\approx25.7\%$;
throughput inferred from reciprocal mean latency increases by
$646.76/480.71-1\approx34.5\%$.
Notably, the reported $1.35\times$ speedup is a conservative estimate, since the timing sample invokes prediction more frequently (63.2\%) than the full LIBERO-Plus evaluation (58.9\%).

\begin{table}[!b]
    \centering
    \small
    \setlength{\tabcolsep}{4pt}
    \caption{\textbf{Inference latency on matched observations.}
    Each configuration processes the same 416 observations three times
    using a single RTX 4090 with BF16 and no compilation.}
    \label{tab:inference_latency}
    \begin{tabularx}{\columnwidth}{@{}Xr@{}}
        \toprule
        Method & \shortstack{Mean latency\\(ms/chunk)} \\
        \midrule
        Fast-WAM & 320.44 \\
        PAD & 480.71 \\
        Fast-WAM-Joint & 543.13 \\
        Fast-WAM-IDM, without video decoding & 646.76 \\
        Fast-WAM-IDM, full path with decoding & 836.01 \\
        \bottomrule
    \end{tabularx}
\end{table}

\subsection{Direct-Policy Initialization}
\label{app:initialization}

The direct policy starts from offline behavior cloning on LIBERO
demonstrations spanning the four suites.
Training uses current observations, instructions, and proprioception
with an attention mask that excludes future-video context.
An action flow-matching objective fits demonstrated action sequences,
updating the visual and action LoRA factors while keeping the
pretrained backbone fixed.
The adapters target self-attention and cross-attention projections
and feed-forward layers.
Both adapters are loaded from the same BC checkpoint before each
suite's independent online training.

The predictive branch uses $W_0$ with both adapters disabled.
The Gate is initialized separately, and the critic receives a fresh
value head on a frozen image--language encoder.
During critic-only warm-up, routes are independent Bernoulli draws
with probability $0.5$, and both branch costs are zero.
Only the value head is updated.
Gate and adapter parameters remain at their initialized values,
and prices remain zero until joint training begins.
Warm-up advances the shared training schedule.

\subsection{Gate Architecture and Feature Paths}
\label{app:gate}

The Gate reads $\mathrm{KV}_t^{\mathrm{cur}}$, the self-attention keys
and values of the current-frame tokens, from layers 14--19 (zero-based)
of the 30-layer video DiT.
Four learned query tokens of width 256 attend to these banks through
separate blocks with layer-index embeddings and a feed-forward
expansion factor of four.
Mean pooling of the output query tokens gives the visual representation.
The language pathway reads the cached text-encoder embeddings
$\boldsymbol{\ell}_t$, before either DiT applies its own text projection,
and applies layer normalization, masked mean pooling, and a linear projection.
The current-state pathway normalizes and projects proprioception.
A separate projection maps the preceding $H=4$ chunk-boundary states
into a GRU of hidden width 256.
The four representations are concatenated and passed through layer
normalization and a $1024\rightarrow256\rightarrow1$ MLP with GELU
activation to produce $\mathrm{Gate}_\phi(x_t)$.

Physical history is reset at episode boundaries.
When fewer than $H$ preceding states are available, the oldest state
is repeated; before the first decision, the current state fills the history.
All Gate inputs are strictly causal and restricted to current-step features and proprioceptive history.
All source features are detached, and $\mathrm{KV}_t^{\mathrm{cur}}$ is computed with both adapters disabled.
When routing to the direct branch, the video DiT recomputes the current-frame K/V from the cached VAE latent with $\theta_{\mathrm{vis}}$ enabled.
During direct-policy replay, the current visual and action adapters participate in the forward computation and receive gradients.

\subsection{Geometric Support and Task Targets}
\label{app:geometry}

We apply the released AWE dynamic-programming selector~\citep{awe2023}
to recorded reached end-effector poses and gripper commands.
Its reconstruction error adds position distance to an interpolated
endpoint segment and quaternion angular error under SLERP.
The maximum summed error is compared with threshold $0.005$,
retaining the selector's gripper-transition waypoints.
The threshold applies to this summed error, rather than to separate
position and rotation tolerances.

SAIL-style DBSCAN~\citep{sail2025} clusters waypoint positions within
each demonstration, using a minimum of three samples.
The radius is $3$\,cm for Long and $4$\,cm for Spatial, Object, and Goal.
Demonstrations store one reached pose per action, so each non-noise
waypoint marks the action that reaches it.
We also mark the inclusive interval between consecutive waypoints in
the original temporal sequence when both are non-noise, regardless of
whether their cluster IDs match.
Their union is $\mathcal G_d$.

Demonstration $d$ is partitioned into $N_d$ nonempty execution chunks
of at most $E$ actions, and $q_{d,n}$ is the fractional support defined
in Eq.~\eqref{eq:task_target}.
A final chunk shorter than $E$ uses its actual duration and contributes
one decision.
Coverage remains fractional: all chunks from the task's demonstrations
are pooled before averaging.
The resulting $\beta_j$ is an aggregate usage prior, while individual
routes are learned from mixed-policy returns.

\subsection{Prediction-Rate Controller}
\label{app:controller}

Let $\mathcal E_{j,k}$ be the executed chunks of task $j$ in rollout $k$.
In PAD the sampled route always controls its chunk, so every executed
chunk is a Gate decision; padding after episode termination is excluded.
The behavior rate is
\begin{equation}
    \rho_{j,k}
    =\frac{1}{|\mathcal E_{j,k}|}
      \sum_{t\in\mathcal E_{j,k}}p_t.
    \label{eq:rate_feedback}
\end{equation}
It averages the behavior probabilities recorded during collection,
which include exploration.
We use the current rollout mean without temporal smoothing.

Prices start at zero and remain fixed throughout each rollout.
Eq.~\eqref{eq:price_update} is the complete update, with
$\eta_c=0.0025$, $\Delta_c=0.005$, and $c_{\max}=0.1$.
Its indicator term removes a price whose sign opposes the current error;
this removal is itself limited by $\Delta_c$, so a large opposing price
is released over several rollouts.
Prices are held when the error is zero or a task has no executed chunk,
and an update affects only the next rollout.
Since an episode's environment return is at most one, $c_{\max}=0.1$
would charge a tenth of a success per chunk; the prices reached in our
runs stay below $0.024$ in magnitude.

Every executed chunk pays one branch cost, including a final chunk
shortened by episode termination; padding after termination carries no
reward, cost, or loss.
No costs or price updates are applied during critic-only warm-up.
This controller operates solely by shaping training returns.

\subsection{Critic, Advantages, and Policy Replay}
\label{app:optimization}

\paragraph{Value estimation.}
The critic pools valid image--language features from the frozen encoder
of a $\pi_{0.5}$ checkpoint~\citep{pi052025} fine-tuned on LIBERO and
applies a trainable
$2048\rightarrow1024\rightarrow512\rightarrow256\rightarrow1$ value head
parameterized by $\psi$.
It receives the current external and wrist images and the instruction,
without the Gate's proprioceptive history.
The chunk reward $r_t^{\mathrm{env}}$ sums the per-step success rewards
within the chunk: it is $1$ at the first success and $0$ otherwise, and
the environment gives no dense reward or step penalty.
The branch cost is subtracted before GAE.
The discount is $0.99$ and the GAE parameter is $0.95$.
Recorded episode boundaries stop the recursion, while ongoing
trajectories use the value at the rollout boundary for bootstrapping.
Post-terminal padding is masked out.
Advantages are normalized jointly over valid mixed-policy chunks
before selecting the samples used by each actor loss.

With $\widehat G_t$ the GAE return target, $\psi_{\mathrm{old}}$ the
value-head parameters at collection, and $\operatorname{huber}$ the Huber
loss with threshold $10$, the value loss is
\begin{equation}
\begin{aligned}
    V_t^{\mathrm{clip}}
    &=V_{\psi_{\mathrm{old}}}(o_t)+\operatorname{clip}\bigl(
      V_\psi(o_t)-V_{\psi_{\mathrm{old}}}(o_t),\,\pm0.2\bigr),\\
    \mathcal L_V(\psi)
    &=\mathbb E_{t\in\mathcal D}\Bigl[\max\bigl\{
      \operatorname{huber}(\widehat G_t-V_\psi(o_t)),\\
    &\qquad\qquad\quad\operatorname{huber}(\widehat G_t-V_t^{\mathrm{clip}})
      \bigr\}\Bigr].
\end{aligned}
    \label{eq:value_loss}
\end{equation}
Gate PPO requires a valid sampled route controlling the current chunk.
Direct PPO requires a chunk executed by the direct branch with a recorded
Flow transition; online distillation uses the same eligibility mask and
its stored target.
Value regression uses valid chunks from both branches.
Each loss is averaged over its own selected samples.

\paragraph{Policy ratios and PPO losses.}
Let $\ell_{\theta,t}$ denote the direct-policy transition score in
Eq.~\eqref{eq:flow_transition_score} below.
The Gate and direct-policy ratios are
\begin{equation}
\begin{aligned}
    R_t^{\mathrm G}
    &=\frac{\mu_\phi(g_t\mid x_t)}
            {\mu_{\phi_{\mathrm{old}}}(g_t\mid x_t)},\\
    R_t^{\mathrm D}
    &=\exp\bigl(\ell_{\theta,t}-\ell_{\theta_{\mathrm{old}},t}\bigr).
\end{aligned}
    \label{eq:policy_ratios}
\end{equation}
Here, $\phi_{\mathrm{old}}$ and $\theta_{\mathrm{old}}$ are the
parameters used to collect the rollout.
Both Gate probabilities include the exploration mixture in
Eq.~\eqref{eq:behavior_gate}.
With PPO clipping threshold $\epsilon$ and
$\bar R=\operatorname{clip}(R,1-\epsilon,1+\epsilon)$, we minimize
\begin{equation}
\begin{aligned}
    \mathcal L_{\mathrm G}(\phi)
    &=-\mathbb E_{t\in\mathcal D}\bigl[\min\bigl(
      R_t^{\mathrm G}\widehat A_t,\,
      \bar R_t^{\mathrm G}\widehat A_t\bigr)\bigr],\\
    \mathcal L_{\mathrm D}(\theta)
    &=-\mathbb E_{t\in\mathcal D_{\mathrm D}}\bigl[\min\bigl(
      R_t^{\mathrm D}\widehat A_t,\,
      \bar R_t^{\mathrm D}\widehat A_t\bigr)\bigr].
\end{aligned}
    \label{eq:separate_ppo}
\end{equation}
Each ratio is clipped independently.
$\mathcal L_{\mathrm G}$ updates only $\phi$, while
$\mathcal L_{\mathrm D}$ updates both direct-policy adapters
$\theta=(\theta_{\mathrm{vis}},\theta_{\mathrm{act}})$.
The predictive policy remains frozen and has no action-policy update.

\paragraph{Direct-policy transition likelihood.}
The ten action denoising steps use normalized noise levels
$\tau_0>\cdots>\tau_{10}=0$.
For a direct-control chunk $t$, sample
$i_t$ uniformly from $\{0,\ldots,8\}$.
All other transitions use ODE updates, as do all predictive chunks.
At the sampled step, the full noisy action sequence
$z_{t,i_t}\in\mathbb R^{M\times 7}$, with seven action dimensions,
undergoes the Gaussian Flow-SDE transition of \citet{pirl2025}.
Writing its mean as $\bar z_{\theta,t,i_t}$ and its variance as
$\nu_{i_t}^2(\tau_{i_t}-\tau_{i_t+1})$, both given in
Eq.~\eqref{eq:flow_transition_parameters}, the replay score is the
Gaussian log-density of the first $E$ actions:
\begin{equation}
    \ell_{\theta,t}
    =\log\mathcal N\bigl(z_{t,i_t+1}^{1:E};\,
      \bar z_{\theta,t,i_t}^{\,1:E},\,
      \nu_{i_t}^{2}(\tau_{i_t}-\tau_{i_t+1})\,\mathbf I\bigr).
    \label{eq:flow_transition_score}
\end{equation}
The conditional mean depends on the entire recorded noisy sequence,
the denoising level, and $o_t$.
Replay holds the sampled input and output fixed and recomputes the
direct branch's visual K/V and action velocity with the current adapters.
Subtracting the collection-time score yields
$R_t^{\mathrm D}$ in Eq.~\eqref{eq:policy_ratios}.
The sum covers the first $E$ action coordinates of the sampled
transition, while the generated sequence has length $M$.

For completeness, let
$v=v_\theta(z_{t,i},\tau_i\mid o_t)$ be the velocity predicted by the
adapted action DiT.
The transition uses
\begin{equation}
\begin{aligned}
    \widehat a_0&=z_{t,i}-\tau_i v,\qquad
    \widehat\xi=z_{t,i}+(1-\tau_i)v,\\
    \bar z_{\theta,t,i}
      &=(1-\tau_{i+1})\widehat a_0
       +\Bigl(\tau_{i+1}
         -\frac{\nu_i^2(\tau_i-\tau_{i+1})}{2\tau_i}\Bigr)\widehat\xi,\\
    \nu_i&=0.5\sqrt{\frac{\tau_i}{1-\bar\tau_i}},
\end{aligned}
    \label{eq:flow_transition_parameters}
\end{equation}
where $\widehat a_0$ and $\widehat\xi$ are the predicted clean actions
and noise, $\bar\tau_i=\tau_{i+1}$ at the first step $\tau_i=1$,
and $\bar\tau_i=\tau_i$ otherwise.
The final denoising transition is deterministic.
This transition score defines the optimization surrogate used for
direct control; the Gate likelihood is evaluated separately.

\subsection{Online Distillation Targets and Flow Matching}
\label{app:online_bc}

During rollout collection, the frozen predictive policy receives
the same observation, instruction, and proprioception as each
selected direct-control sample.
It generates future video and uses ODE action denoising.
Its initial action noise is shared with the direct sample, while
future-video noise uses a separate seeded stream.
The full normalized $M$-action target $\mathbf a_t^{\mathrm P}$ is
detached, stored with the sample, and never executed.

For Gaussian noise $\xi$ and normalized noise level $\tau$, let
$z_\tau=(1-\tau)\mathbf a_t^{\mathrm P}+\tau\xi$.
The online distillation loss is
\begin{equation}
\begin{aligned}
    &\mathcal L_{\mathrm{dist}}(\theta)\\
    &\quad=\mathbb E_{t\in\mathcal D_{\mathrm D},\,\tau,\xi}
       \Bigl[w(\tau)\operatorname{MSE}\bigl(
       v_\theta(z_\tau,\tau\mid o_t),\,
       \xi-\mathbf a_t^{\mathrm P}\bigr)\Bigr].
\end{aligned}
    \label{eq:online_bc}
\end{equation}
The MSE averages all $M$ actions and action dimensions, including
the unexecuted suffix.
Both direct adapters receive gradients; the predictive policy and Gate
do not.

The pretrained action scheduler samples $\omega$ uniformly on $[0,1]$
and sets $\tau=5\omega/(1+4\omega)$.
Its training weight is the normalized, minimum-subtracted curve
$y(\tau)=\exp[-2(\tau-\tfrac12)^2]$.
Specifically, for the reference grid
$\tau_n=5(n/1000)/(1+4n/1000)$, $n=1,\ldots,1000$,
let $y_{\min}=\min_n y(\tau_n)$ and
$Z=\frac{1}{1000}\sum_n[y(\tau_n)-y_{\min}]$.
Then $w(\tau)=[y(\tau)-y_{\min}]/(Z+10^{-10})$.
Replay assigns a fixed seeded draw of $\tau$ and $\xi$ to each
collected sample, retaining the same inputs when that sample is replayed.

\subsection{Deployment and Prediction-Usage Accounting}
\label{app:deployment}

Deployment samples the Gate's learned Bernoulli distribution with
$\varepsilon_g=0$.
The selected branch generates $M=32$ actions with ten ODE denoising
steps from seeded Gaussian initial noise.
Up to the first $E=10$ actions are executed before the next observation.
Episode resets clear physical history.
Routing and noise draws in benchmark evaluations are keyed by the evaluation seed and episode identifiers to ensure reproducible full-benchmark comparisons. Diagnostic trajectory recording (Appendix~\ref{app:behavior_protocol}), which additionally enables VAE video decoding and an extended 700-step horizon across all suites, uses a separate logging configuration to capture full visual rollouts and prolonged recovery behaviors.
The critic, distillation targets, and rate controller are absent.

Training regulates the behavior probability in
Eq.~\eqref{eq:behavior_gate}.
For the same states and parameters, its relation to the base Gate
probability is
\begin{equation}
    \overline{\sigma(\mathrm{Gate}_\phi(x))}
    =\frac{\rho_{j,k}-\varepsilon_g/2}{1-\varepsilon_g}.
    \label{eq:behavior_base_rate}
\end{equation}
We report the realized fraction of predictive chunks among all executed
chunks.

Per-chunk inference cost includes current-frame feature extraction,
the Gate, and all computation in the selected branch, including the
adapted visual pass for the direct branch.
Prediction usage measures the fraction of chunks that generate future video, while end-to-end latency measurements are reported in Table~\ref{tab:inference_latency}.

%% file: sec/Y_extra_experiments.tex
\onecolumn
\begingroup
\setlength{\multicolsep}{6pt plus 1pt minus 1pt}
\begin{multicols}{2}
\raggedcolumns
\section{Additional Experiments and Analysis}
\label{app:additional_experiments}

\subsection{Diagnostic Trajectory Recording Protocol}
\label{app:behavior_protocol}

To inspect step-level execution and decoded future predictions without
adding recording overhead to full-benchmark evaluation, we record separate
diagnostic trajectories for the 1,048 LIBERO-Plus cases in which PAD
succeeded and Fast-WAM-IDM failed in Table~\ref{tab:plus_perturbations}
(215 Spatial, 216 Object, 274 Goal, and 343 Long cases).
In this logging pass, we run Fast-WAM-IDM, the official direct Fast-WAM
checkpoint, and PAD with full VAE video decoding and dual-camera frame
logging enabled, using a uniform limit of 700 control steps across all
four suites (excluding the 30 initial settling steps).
This horizon supports inspection of longer execution sequences.
The aggregate LIBERO-Plus success rates and episode lengths in the main
text use the full 10,030-episode evaluations
(Table~\ref{tab:plus_perturbations} and Section~\ref{sec:efficiency}),
separately from this diagnostic pass.

Each three-method comparison uses the corresponding task variant
and initial state, generates 32 actions, and executes up to ten
actions per chunk.
We record one new episode per method for each selected case.

We retain both fixed- and wrist-camera observations at every
executed control step, together with the sampled route at each chunk
boundary.
The saved prediction contains nine frames at four-action offsets.
Future-error panels compare the prediction actually used by the
action policy with the observed frame at the same offset within
the executed ten-action prefix.
The decoded input frame is included to distinguish reconstruction
differences from changes introduced in the generated future.
Full-camera panels place the fixed view on the left and the wrist
view on the right, without contrast changes.

\subsection{Additional Routing and Continuation~Examples}
\label{app:additional_routing}

\paragraph{Trajectory continuation after a shared prefix.}
In the main drawer-placement example (Goal2358, Figure~\ref{fig:policy_continuation}), we compare successful diagnostic rollouts of all three methods. PAD and IDM produce the same first 100 actions, with identical recorded observations, end-effector poses, and gripper states through step 100. Figure~\ref{fig:policy_continuation_full} shows the full end-effector trajectories, AWE waypoints, and executed route intervals. PAD uses direct control from steps 100--169 for grasping and local adjustment, then resumes prediction at step 170 for transport, completing in 202 steps compared with 357 for IDM and 375 for direct Fast-WAM.

\paragraph{Sustained direct execution.}
In Goal182, PAD makes three predictive calls at steps 10, 20, and 40,
then uses direct control from step 50 to successful completion at step 106.
The direct segment performs grasping, transport, and placement of the
cream-cheese box in the bowl.
Direct Fast-WAM succeeds in 392 steps, while IDM fails.
\end{multicols}

\begin{figure}[H]
    \centering
    \includegraphics[width=0.92\linewidth]{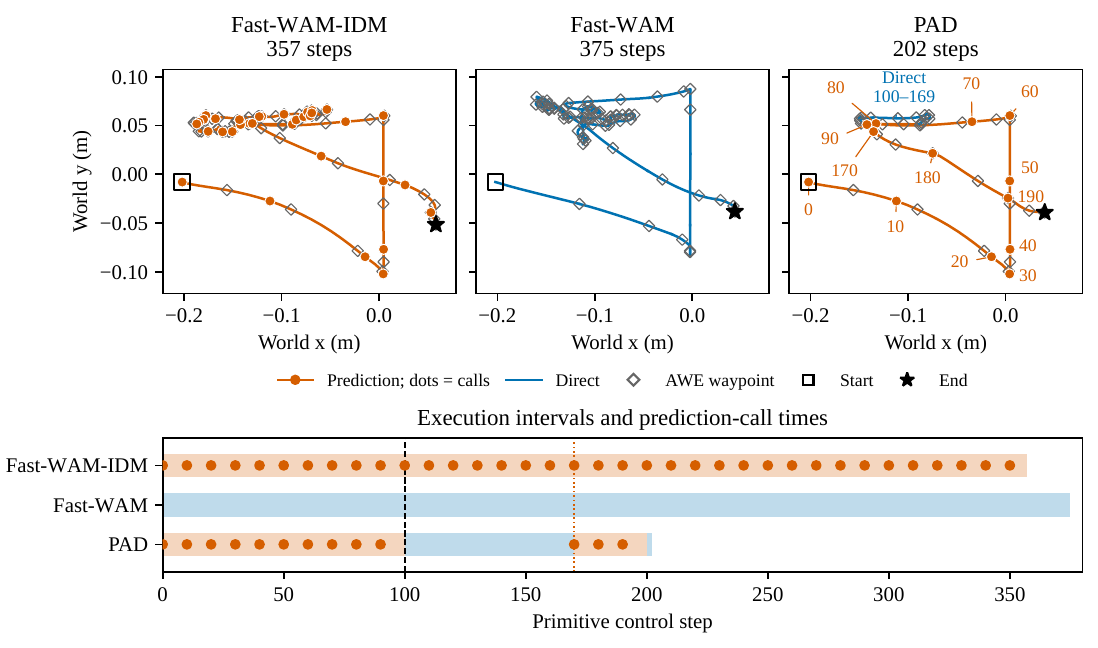}
    \caption{\textbf{Drawer placement under a lighting shift (Goal2358).}
    Top: equal-scale end-effector $xy$ trajectories, AWE waypoints,
    and prediction-call locations.
    Bottom: executed routes and prediction-call times.
    Dashed and dotted lines mark PAD's first direct chunk and
    resumption of prediction, respectively.}
    \label{fig:policy_continuation_full}
\end{figure}

\begin{figure}[H]

\paragraph{Additional completion-length comparisons.}
Figures~\ref{fig:completion_object}--\ref{fig:completion_bowl} show end-effector trajectories and executed routes for six additional representative episodes across all four suites, illustrating how PAD's adaptive routing reduces redundant local adjustments.
\begin{multicols}{2}
\raggedcolumns\noindent
In Object497 and Object517, PAD completes butter placement in
217 and 145 steps, compared with 366 and 198 for IDM and
325 and 247 for direct Fast-WAM.
\par\columnbreak\noindent
PAD reaches sustained transport earlier, while the baselines spend
longer adjusting around the butter; in Object497, Fast-WAM also
drops it back onto the table before grasping again.
\end{multicols}
    \par\medskip
    \centering
    \includegraphics[width=\linewidth,trim=0bp 10bp 0bp 8bp,clip]{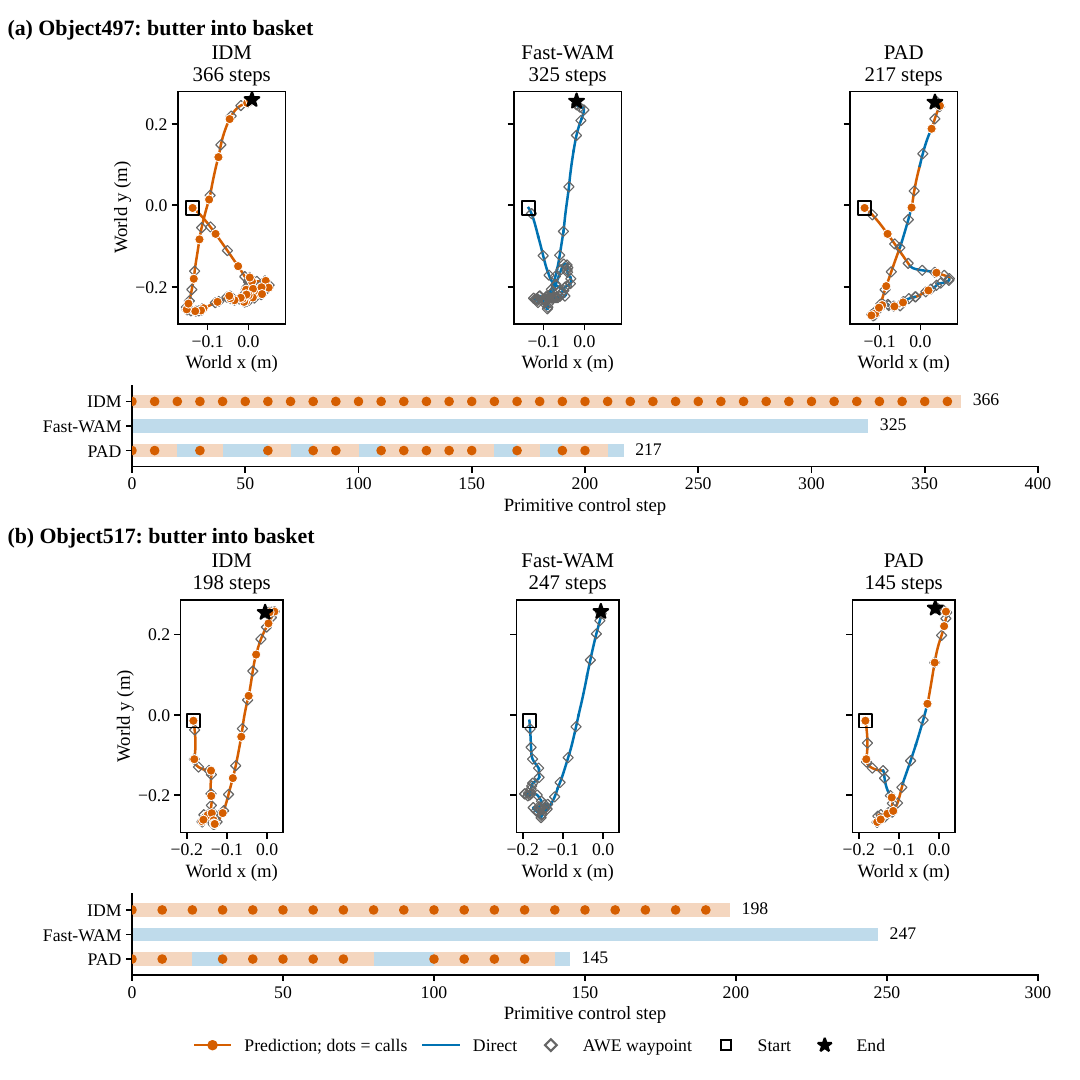}
    \caption{\textbf{Shorter butter-placement episodes.}
    Object497 and Object517 use different robot initial states.
    For each case, the upper panels show equal-scale end-effector $xy$
    trajectories, AWE waypoints, and prediction-call locations;
    the lower panel shows executed routes and prediction-call times,
    following the encoding in Figure~\ref{fig:policy_continuation_full}.}
    \label{fig:completion_object}
\end{figure}

\begin{figure}[H]
\begin{multicols}{2}
\raggedcolumns\noindent
In Goal2383 and Long737, the methods make similar early progress
opening the drawer and turning on the stove, respectively.
PAD then grasps and transports the target sooner, completing in
178 and 330 steps versus IDM's 334 and 472 and Fast-WAM's 281 and 413.
\par\columnbreak\noindent
IDM spends longer near the bowl or pot handle, while Fast-WAM
returns the bowl to the table in Goal2383 and adjusts longer
around the handle in Long737.
\end{multicols}
    \par\medskip
    \centering
    \includegraphics[width=\linewidth,trim=0bp 10bp 0bp 8bp,clip]{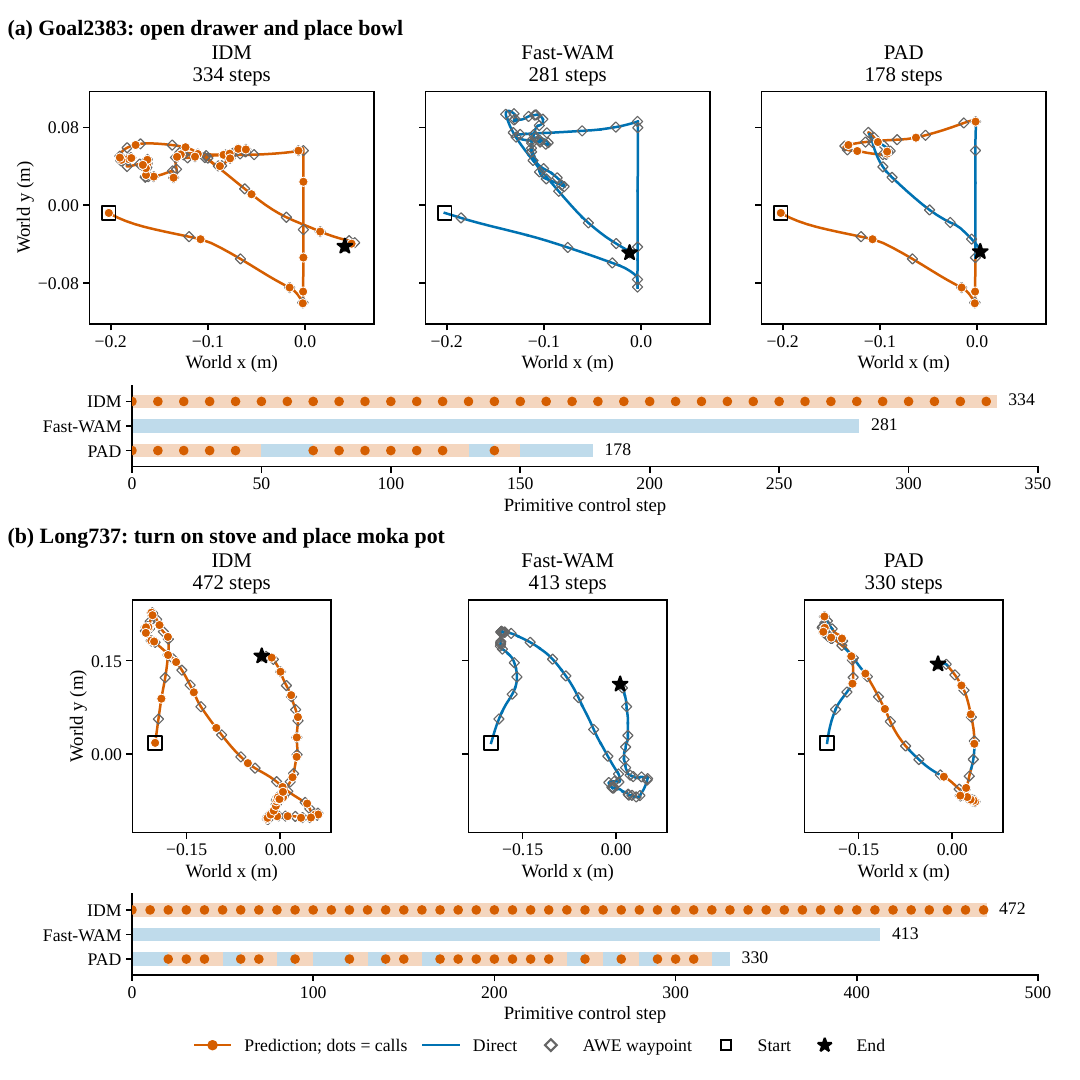}
    \caption{\textbf{Shorter episodes after opening or activation.}
    Goal2383 opens a drawer and places a bowl inside;
    Long737 turns on the stove and places a moka pot on it.
    For each case, upper panels compare equal-scale end-effector $xy$
    trajectories; lower panels show executed routes and prediction-call times.
    Numbers at the ends of the timelines give completion lengths.}
    \label{fig:completion_multistage}
\end{figure}

\begin{figure}[H]
\begin{multicols}{2}
\raggedcolumns\noindent
Spatial239 and Goal648 show the same advantage in bowl placement:
PAD finishes in 123 and 91 steps, compared with 181 and 139 for
IDM and 158 and 261 for Fast-WAM.
\par\columnbreak\noindent
In Spatial239, IDM drops the bowl during transport and grasps it
again, while Fast-WAM spends longer at the initial pickup.
In Goal648, PAD begins transport earlier and reaches the plate
while both baselines are still working around the bowl.
\end{multicols}
    \par\medskip
    \centering
    \includegraphics[width=\linewidth,trim=0bp 10bp 0bp 8bp,clip]{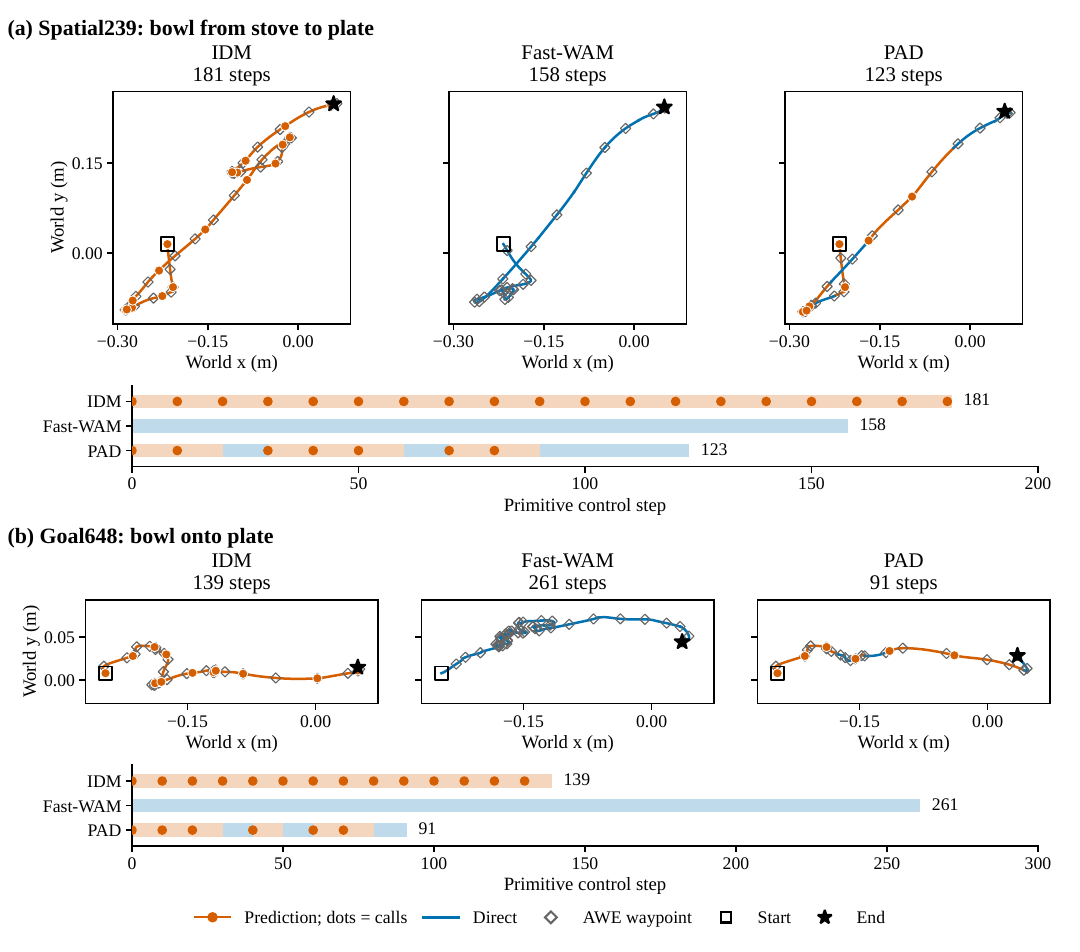}
    \caption{\textbf{Shorter bowl-placement episodes.}
    PAD carries the bowl to the plate earlier in Spatial239 and Goal648.
    For each case, upper panels compare equal-scale end-effector $xy$ trajectories
    with AWE waypoints and prediction-call locations;
    lower panels show executed routes, prediction-call times,
    and completion lengths.}
    \label{fig:completion_bowl}
\end{figure}

\newpage
\subsection{Training and Routing Control Comparisons}
\label{app:control_comparisons}
\begin{multicols}{2}
\raggedcolumns



\paragraph{Shared 50\% prediction-rate target.}
\label{app:uniform_target_comparison}
For the shared-target comparison, we train mixed policies with a single
50\% prediction-rate target in each suite.
Their controller averages eligible Gate probabilities across tasks
and adjusts one shared branch price to regulate that mean toward
the $[0.47,0.53]$ target band.
The Gate still learns state-dependent routing jointly with both direct
LoRA adapters, using PPO and online distillation.
All four runs use the same BC initialization, seed 42, 84 rollout
environments, and distillation weight 0.2 as PAD.
They use 10 critic-only warm-up iterations and initial Gate, adapter,
and value-head learning rates of $3\times10^{-5}$, $10^{-5}$,
and $10^{-4}$, with a 200-iteration cosine schedule.

The actual prediction fraction is 53.95\%.
Table~\ref{tab:uniform_target_suites} gives the suite-level comparison.

\columnbreak
\begin{table}[H]
    \centering
    \setlength{\tabcolsep}{4pt}
    \renewcommand{\arraystretch}{1.2}
    \caption{\textbf{Shared-target mixed policies and PAD on LIBERO-Plus.}
    Shared uses a 50\% training target.
    SR and Pred. are success and executed prediction percentages.}
    \label{tab:uniform_target_suites}
    \begin{tabular*}{\linewidth}{@{\extracolsep{\fill}}lrrrr@{}}
        \toprule
        & \multicolumn{2}{c}{SR$\uparrow$}
        & \multicolumn{2}{c}{Pred.$\downarrow$} \\
        \cmidrule(lr){2-3} \cmidrule(lr){4-5}
        Suite & Shared & PAD & Shared & PAD \\
        \midrule
        Spatial & 78.56 & 79.52 & 55.69 & 62.50 \\
        Object & 76.41 & 76.89 & 48.06 & 52.27 \\
        Goal & 66.23 & 68.35 & 65.46 & 56.83 \\
        Long & 65.90 & 70.31 & 47.83 & 63.06 \\
        \midrule
        All & 71.66 & 73.66 & 53.95 & 58.89 \\
        \bottomrule
    \end{tabular*}
\end{table}
\end{multicols}

\begin{multicols}{2}
\raggedcolumns
\paragraph{Geometry-supervised Gate protocol.}
\label{app:supervised_gate}
AdaWAM~\citep{adawam_2026} supervises textual and visual reasoning
decisions with demonstration-derived annotations.
We adapt this approach to PAD's predictive/direct choice by replacing
its deployed Gate with one trained to predict our binary
geometric labels.
We retain PAD's predictive and direct-policy weights,
including both direct LoRA adapters, and train a separate Gate with
the same architecture, frozen feature sources, and causal inputs
as Eq.~\eqref{eq:gate_inputs}.
Each training demonstration chunk supplies an input $x_{d,n}$ and
the binary target $y_{d,n}\in\{0,1\}$, which is $1$ when the first
action of chunk $n$ lies in $\mathcal G_d$.
This label uses only the chunk's first action, whereas $\beta_j$
averages the fractional coverage $q_{d,n}$ of whole chunks.
For $p_\eta(x)=\sigma(\mathrm{Gate}_\eta(x))$, the supervised objective is
\begin{equation}
\begin{aligned}
    \mathcal L_{\mathrm{geo}}(\eta)=-\frac{1}{N}\sum_{d,n}
    \big[&y_{d,n}\log p_\eta(x_{d,n})\\
    &+(1-y_{d,n})\log(1-p_\eta(x_{d,n}))\big],
\end{aligned}
    \label{eq:supervised_gate_control}
\end{equation}
where $N$ is the number of training chunks.
All retained chunks receive equal weight.
The input precedes the supervised action; a chunk is excluded if
its preceding observation is unavailable.
We derive labels only from the demonstration dataset and split training
and validation by complete demonstrations within each task.
Gate inputs contain only information available before the current
routing decision.

\columnbreak
The supervised Gate samples Bernoulli routes from $p_\eta(x)$,
using the same deployment rule as PAD.
Its binary target describes demonstration geometry; its mean
probability can change on states visited under distribution shift.
For the random control, each task's Bernoulli probability is set to PAD's realized executed prediction rate on that task in the full LIBERO-Plus evaluation (i.e., total predictive chunks divided by total executed chunks for that task in Table 1), held fixed throughout the random-control evaluation. Across all $10\text{,}030$ episodes, PAD's $4.0$-point gain over matched random routing ($73.7\%$ vs. $69.7\%$) corresponds to roughly $400$ additional successful episodes. 

Table~\ref{tab:ablation} reports success over 10,030 LIBERO-Plus
episodes and prediction usage as the fraction of executed chunks
assigned to the predictive policy.
Taskwise probability matching does not force equal aggregate usage:
different routing rules can change episode lengths and the relative number
of chunks contributed by each task.

\end{multicols}

%
%
%

\newpage
\subsection{Additional Prediction and Execution Comparisons}
\label{app:prediction_execution}


In diagnostic reruns of the 1,048 LIBERO-Plus cases in which PAD succeeded
and IDM failed in the full benchmark evaluation (Appendix~\ref{app:behavior_protocol}),
we found that most IDM failures fell into three categories. IDM grasped
or continued to manipulate the wrong object in 24\% of its failures,
failed to acquire or grasp the target in 27\%, and failed to place or
release the target in 33\%. At the start of each action chunk, IDM
conditions its actions on features of a generated video.
In contrast, by dynamically routing between predictive and direct control,
PAD significantly reduces the occurrence of such failures.
Below, we present six additional representative examples illustrating these
three failure modes.
Figure~\ref{fig:future_errors_full} compares the predicted and recorded
views at the same control step for all six cases.
Figure~\ref{fig:spatial16_execution} shows missed grasps in Spatial16 and
Goal680: IDM predicts continued contact, but the gripper lifts empty.
In Spatial303 and Spatial2062 (Figure~\ref{fig:spatial303_execution}), IDM
predicts the target black bowl while the gripper carries a white ramekin
to the plate. Figure~\ref{fig:placement_execution} shows two errors during
placement and release: the bowl ends up beside the stove in Goal342, and
the mug tips outward at the microwave opening in Long2366.

\begin{figure}[H]
    \centering
    \includegraphics[width=\linewidth]{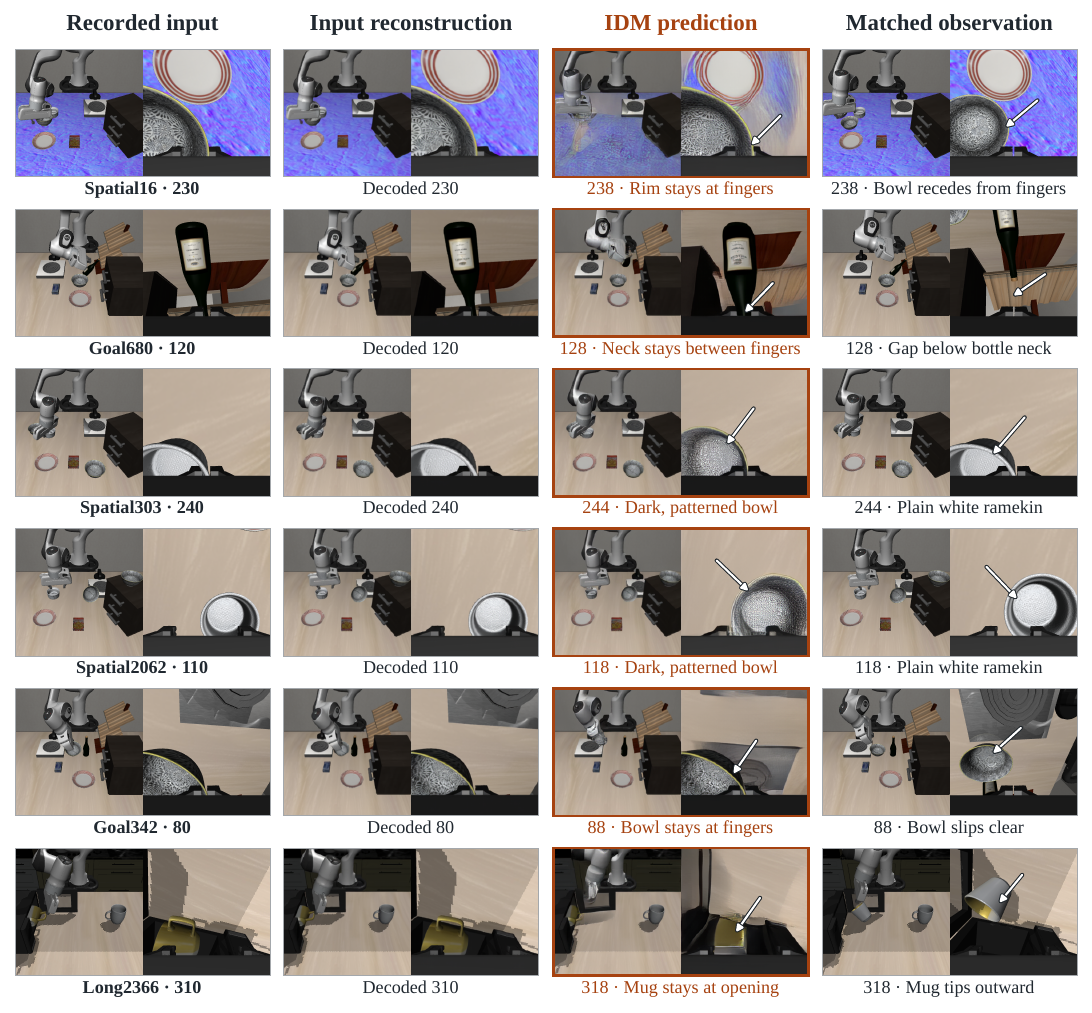}
    \caption{\textbf{IDM predictions and matched observations.}
    Columns show the recorded input, its reconstruction, the IDM-predicted future (orange border), and the matched observation.
    Each panel pairs fixed (left) and wrist (right) views.
    Arrows highlight finger contact (top two rows), bowl identity (middle two), and separation or rotation at placement (bottom two).}
    \label{fig:future_errors_full}
\end{figure}

\newpage
\begin{multicols}{2}
\raggedcolumns\noindent
In Spatial16, the IDM prediction from step 230 keeps the rim of the
black bowl against the fingers at step 238. During the 4.2\,cm lift,
IDM keeps issuing a close command.
The recorded wrist view shows the rim receding; by step 350 the arm
has moved away and the bowl is still on the table. PAD instead aligns
under prediction (steps 190--199), closes under direct control
(200--219), and lifts the bowl under prediction (220--229).
\par\columnbreak\noindent
In Goal680, the prediction from step 120 keeps the wine bottle's neck
between the fingers as the gripper rises. At step 128 the gripper is
8.1\,cm higher, but the recorded wrist view shows a gap between the
fingers and the neck. By step 160 the empty gripper is over the rack
and the bottle is still where it tipped. In PAD's wrist view the neck
remains between the fingers on the way to the rack
(Figure~\ref{fig:spatial16_execution}).
\end{multicols}

\begin{figure}[H]
    \centering
    \includegraphics[width=.92\linewidth,trim=0 5bp 0 5bp,clip]{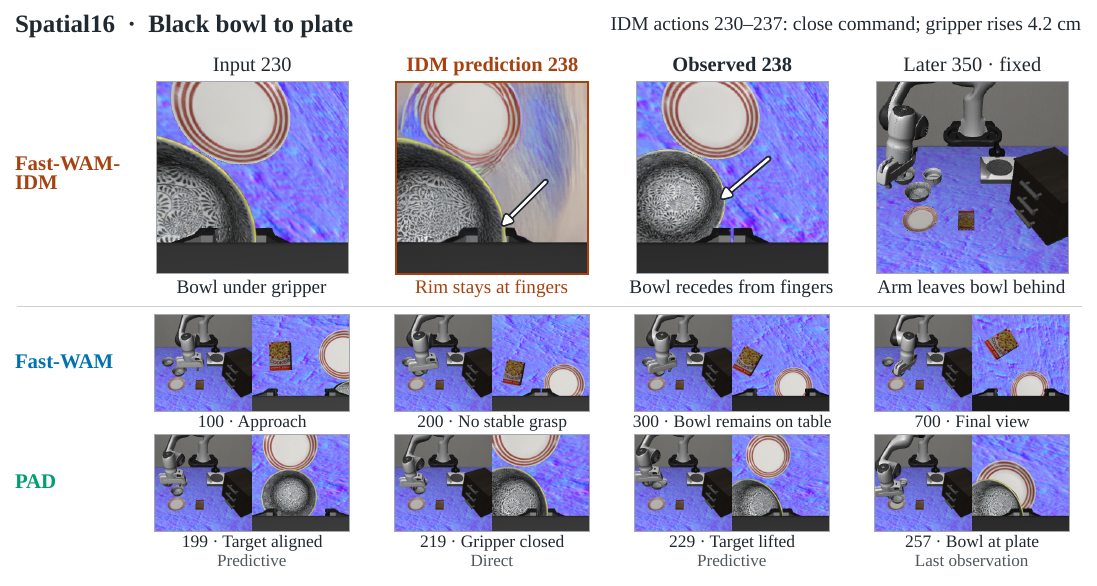}\par\smallskip
    \includegraphics[width=.92\linewidth,trim=0 5bp 0 5bp,clip]{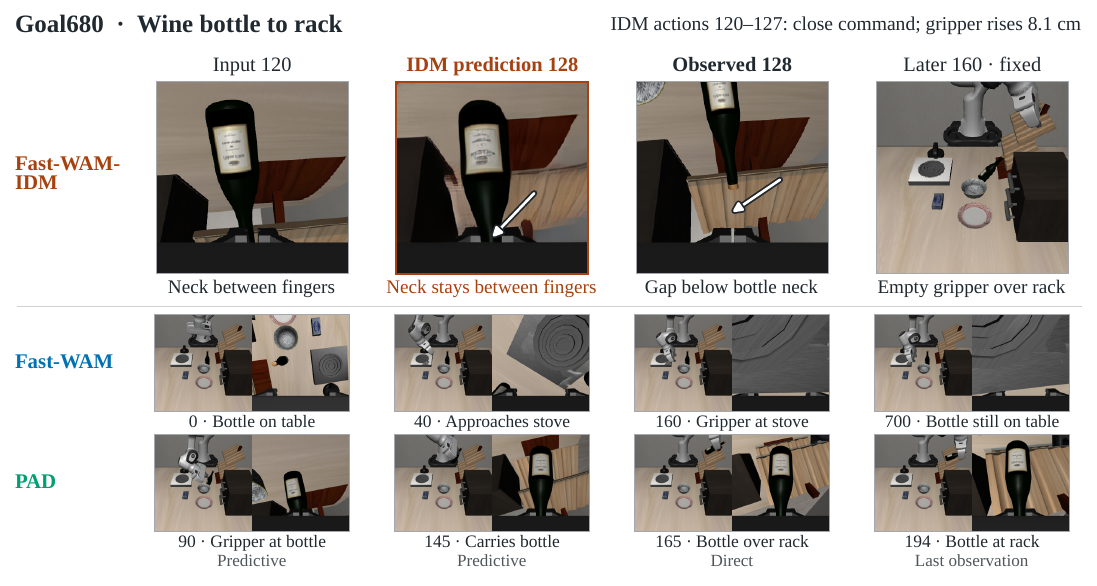}
    \caption{\textbf{Grasp acquisition in Spatial16 (top) and Goal680 (bottom).}
    The middle wrist images compare predicted and observed contact after
    the lift. Above them are the IDM commands and measured gripper motion;
    the last image shows the empty gripper moving on. Fast-WAM and PAD
    rows use their own control steps and pair fixed/wrist views. Labels
    below PAD give its route or mark its last observation.}
    \label{fig:spatial16_execution}
\end{figure}

\newpage
\begin{multicols}{2}
\raggedcolumns\noindent
In Spatial303, the gripper is above a white ramekin at step 190.
IDM predicts that the dark, patterned target bowl will be between the
fingers at step 198 and issues a close command at step 195. The wrist
camera at 198 still shows the plain white ramekin. The substitution
recurs during the lift: the prediction at step 240 gives the held object
the target's yellow rim at 244 (Figure~\ref{fig:future_errors_full}).
By step 320 the ramekin is on the plate.
\par\columnbreak\noindent
In Spatial2062, the same error appears on approach. From step 100 to
108 the open gripper descends 6.5\,cm toward the white ramekin, while
the prediction shows the patterned black bowl at that location. IDM
starts closing at 112; the prediction from 110 again shows the target
at 118, while the camera shows the ramekin. By step 200 the ramekin
is on the plate and the black bowl remains beside the stove. In both
PAD trajectories the patterned black bowl is visible during transport
(Figure~\ref{fig:spatial303_execution}).
\end{multicols}

\begin{figure}[H]
    \centering
    \includegraphics[width=.92\linewidth,trim=0 5bp 0 5bp,clip]{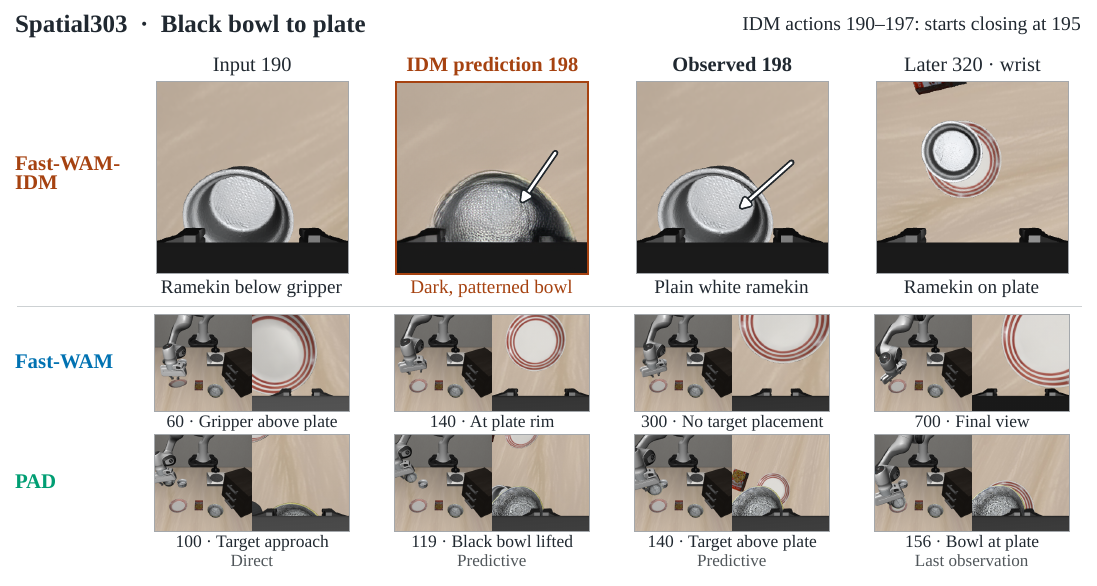}\par\smallskip
    \includegraphics[width=.92\linewidth,trim=0 5bp 0 5bp,clip]{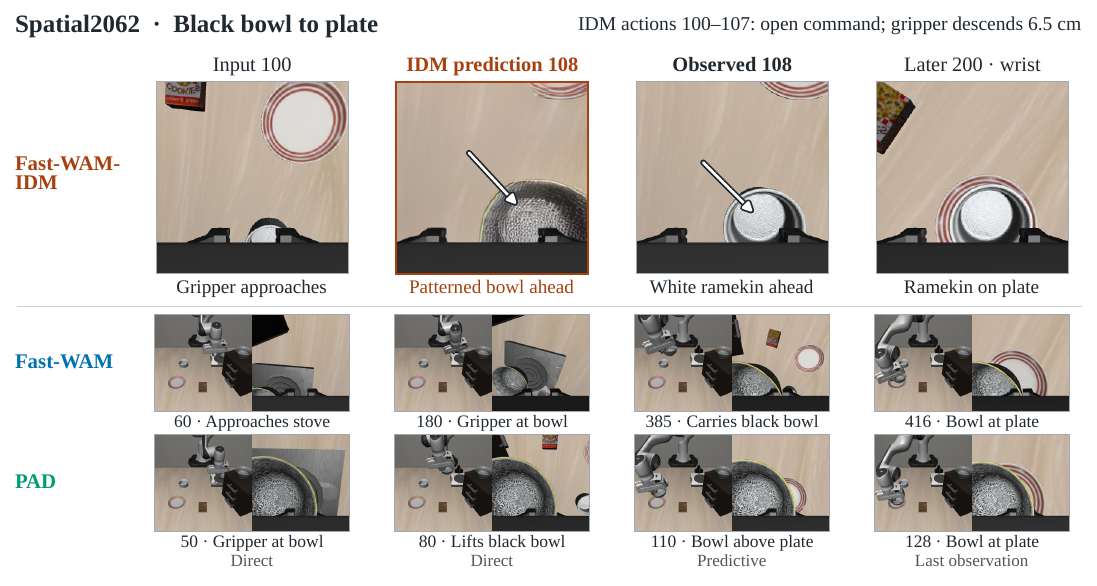}
    \caption{\textbf{Object selection in Spatial303 (top) and Spatial2062 (bottom).}
    The arrows mark the predicted target bowl and the observed white
    ramekin as IDM begins closing in Spatial303 and while it approaches
    in Spatial2062. The last wrist image in each IDM row shows the
    ramekin on the plate. PAD carries the patterned black bowl in each case.}
    \label{fig:spatial303_execution}
\end{figure}

\newpage
\begin{multicols}{2}
\raggedcolumns\noindent
In Goal342, IDM's prediction from step 80 keeps the bowl at the
fingertips as the gripper rises toward the stove. IDM maintains a close
command, but at step 88 the camera already shows the bowl clear of the
fingers. At step 120 the empty gripper is over the burner and the bowl
is on the table beside it. PAD aligns the bowl under direct control
(steps 70--89), then positions it over the burner under prediction (90--99).
\par\columnbreak\noindent
In Long2366, the prediction from step 310 keeps the yellow-and-white
mug at the microwave opening. IDM holds the gripper open as it rises.
At step 318 the actual mug has already tipped outward; by step 328
it lies on its side on the table. PAD adjusts the mug at the opening
under direct control (steps 160--169), releases it inside under
prediction (170--189), and closes the door (Figure~\ref{fig:placement_execution}).
\end{multicols}

\begin{figure}[H]
    \centering
    \includegraphics[width=.92\linewidth,trim=0 5bp 0 5bp,clip]{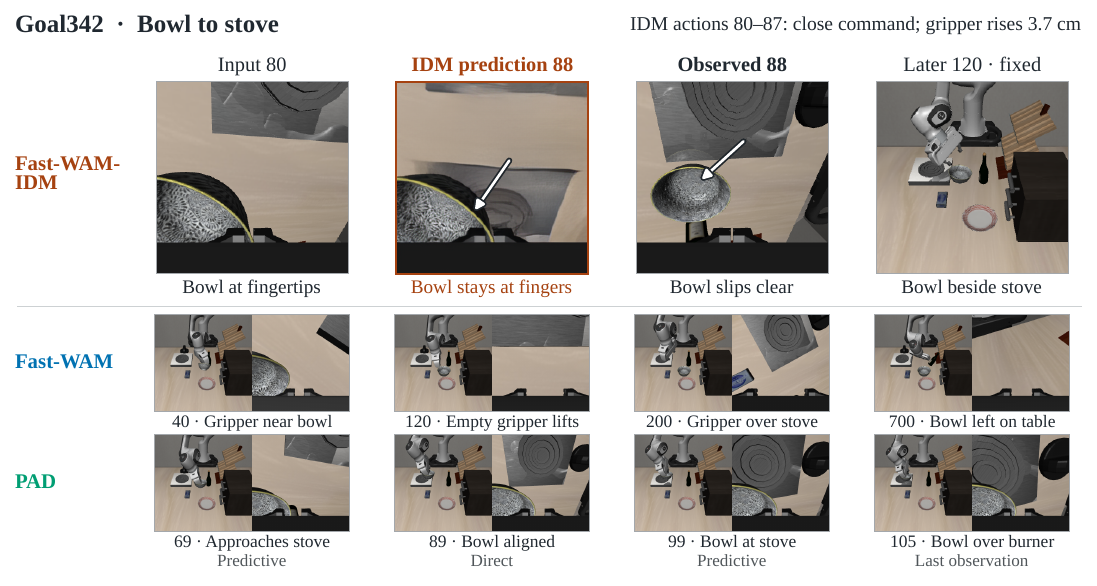}\par\smallskip
    \includegraphics[width=.92\linewidth,trim=0 5bp 0 5bp,clip]{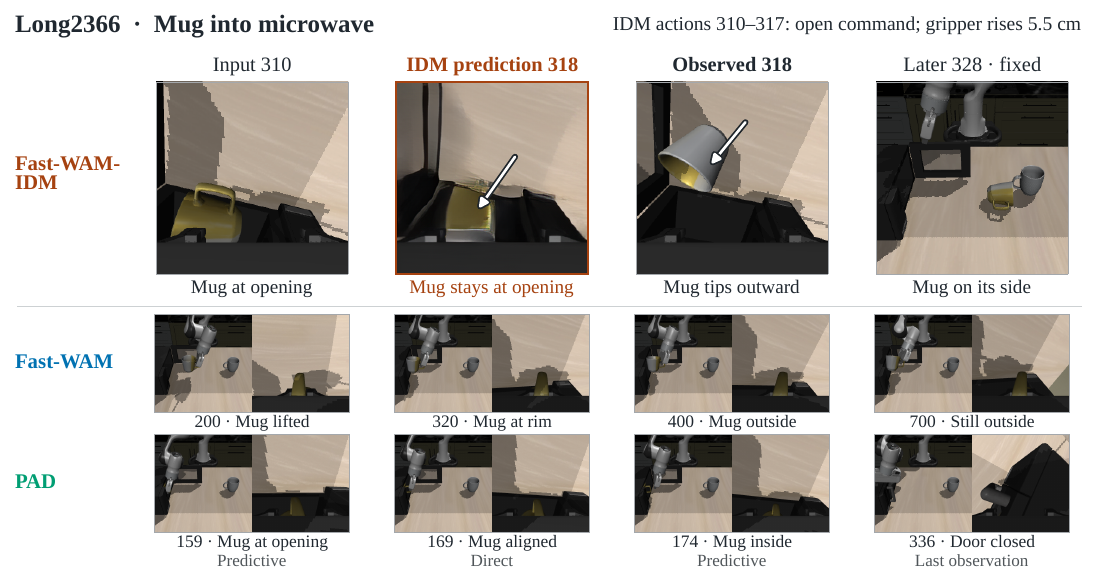}
    \caption{\textbf{Placement and release in Goal342 (top) and Long2366 (bottom).}
    At step 88 in Goal342, the bowl is still at the fingers in the IDM
    prediction but has separated in the observation. At step 318 in
    Long2366, the prediction leaves the mug at the microwave opening
    while the observation catches it tipping out. The later fixed views
    show where each object lands.}
    \label{fig:placement_execution}
\end{figure}
\endgroup

%% file: sec/Z_real_world.tex
\twocolumn[{
\section{Real-World Experimental Settings}
\label{app:real_world_settings}
\noindent
\begin{minipage}[t]{\dimexpr(\textwidth-\columnsep)/2\relax}
    \centering
    \captionsetup{type=figure}
    \includegraphics[height=0.92\linewidth]{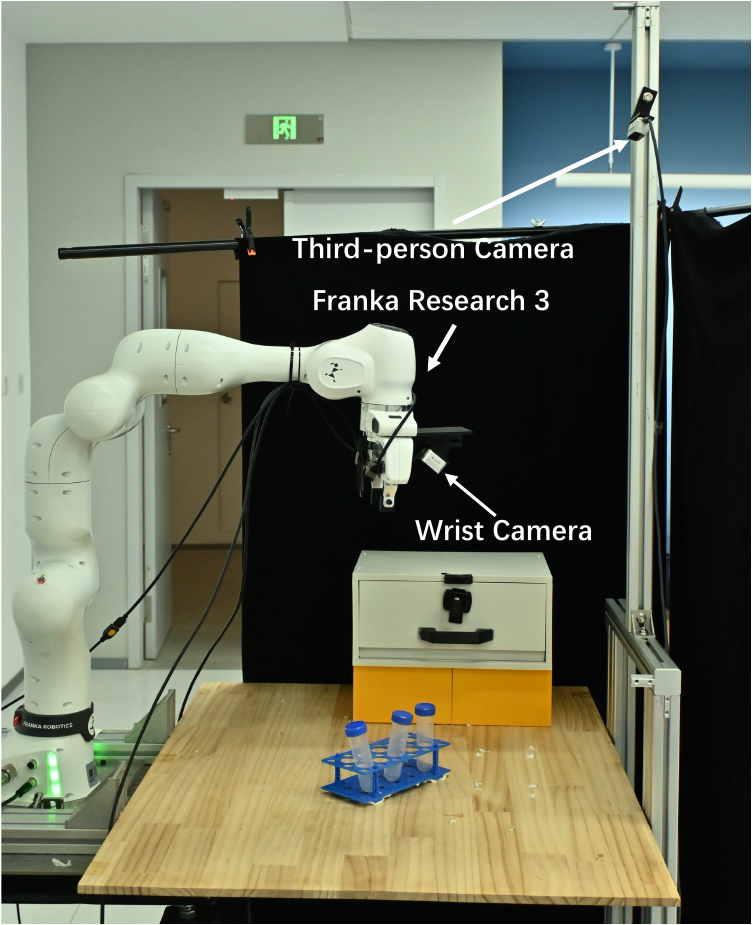}
    \caption{\textbf{Real-world robotic platform.}
    Franka arm with wrist and third-person cameras.}
    \label{fig:real_world_platform}
\end{minipage}\hfill
\begin{minipage}[t]{\dimexpr(\textwidth-\columnsep)/2\relax}
    \centering
    \captionsetup{type=figure}
    \includegraphics[height=0.92\linewidth]{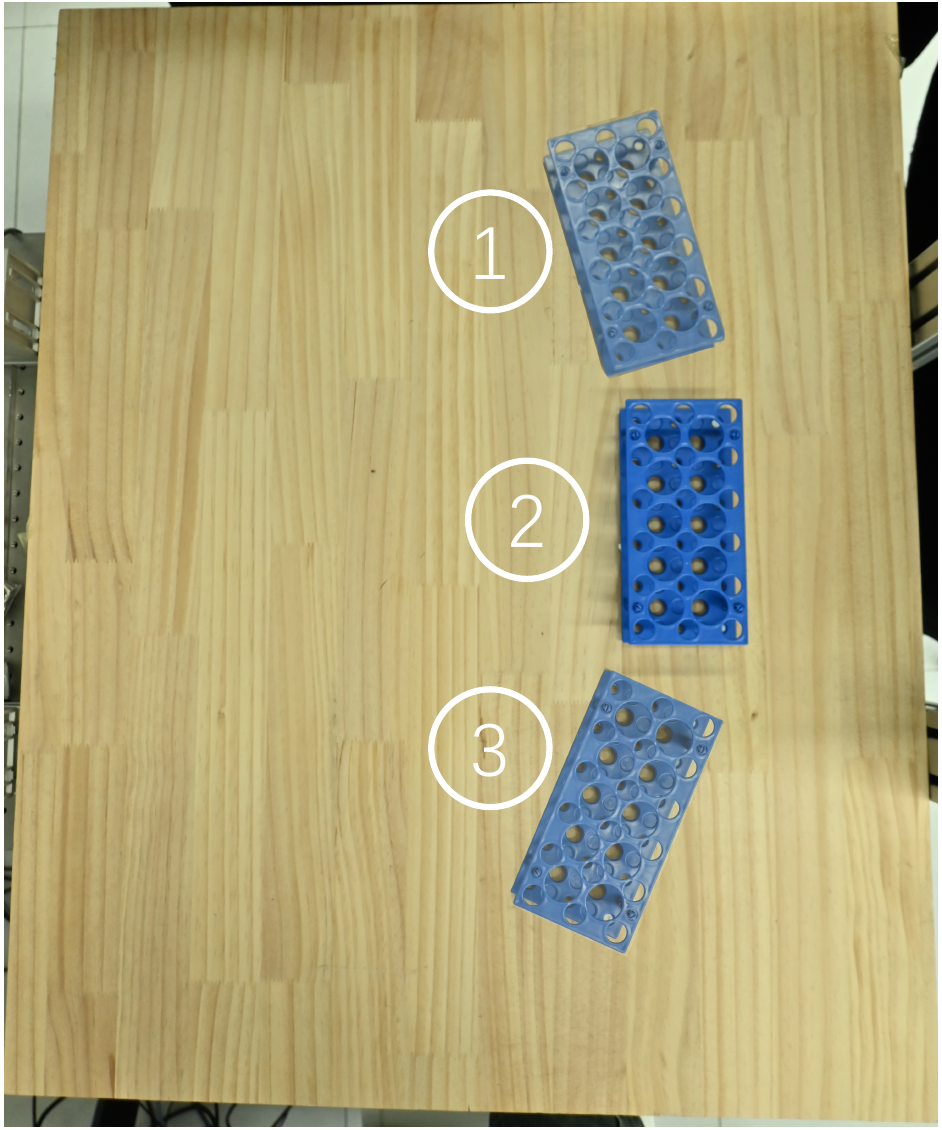}
    \caption{\textbf{Tube rack positions.}
    The three different rack positions used in our real-world tube insertion experiments.}
    \label{fig:rack_positions}
\end{minipage}\par\medskip
}]

\subsection{Platform, Training, and Control}

We use a Franka arm with wrist and third-person Intel RealSense cameras
(Figure~\ref{fig:real_world_platform}).
We compare PAD with direct Fast-WAM and always-predict Fast-WAM-IDM.

\paragraph{Behavior cloning.}
All three methods use the same demonstration dataset for each task.
Tube insertion uses 300 demonstrations, with 100 at each of the three
rack positions and randomized initial tube positions.
Drawer manipulation uses 100 demonstrations, also with randomized
initial tube positions.

\paragraph{Reinforcement learning.}
PAD is trained with proximal policy optimization (PPO), as in the
simulation experiments (Section~\ref{sec:gate_action_learning}).
For each task, training comprises 60 iterations with 10 episodes
collected per iteration, totaling 600 training episodes.
The environment reward is 1 for completing all three insertions or all
four drawer stages, respectively, and 0 otherwise.
The task-specific PAD checkpoint is held fixed across visual conditions.

\paragraph{Action execution.}
Each policy call generates and executes 32 actions ($M=E=32$),
with a control frequency of 10\,Hz.
Episodes have no fixed control-step limit.
An operator manually terminates an episode when judging that the task
can no longer be completed, including when an object is dropped or
is in a position where it can no longer be grasped, or when the robot
remains stuck at the same location for more than ten consecutive attempts.

\newpage
\subsection{Manipulation Tasks}


\paragraph{Sequential tube insertion.}
The robot inserts three 50\,mL test tubes into a rack in sequence
(Figure~\ref{fig:real_world}(a)).
The rack is placed at one of three predefined, fixed positions on
the tabletop, as illustrated in Figure~\ref{fig:rack_positions}.
Each tube has a diameter of 3.0\,cm, and the rack holes have diameters
of 3.05--3.10\,cm.
The resulting diametral clearance is only 0.5--1.0\,mm, requiring
precise alignment at each insertion.

\paragraph{Drawer manipulation.}
The robot locates the locking knob and rotates it by $90^\circ$ to
unlock the drawer, opens it, places a test tube inside, and closes it
(Figure~\ref{fig:real_world}(b)).
These operations form four stages: unlocking, opening, tube placement,
and closure.
During evaluation, the drawer unit starts at one of three tabletop
positions, either centered or shifted 4\,cm forward or backward.

\subsection{Visual Conditions and Trial Allocation}

Each task is evaluated under three visual conditions: the original
setting, background changes, and lighting changes.
Background changes use colored cardstock placed on the tabletop.
Lighting changes vary the color and intensity of RGB illumination
with the room lights switched off.
Both perturbations are applied only at test time.
Each method is evaluated at three positions with five trials per
position and condition, giving 15 trials per task and condition.
Across the two tasks and three conditions, this yields 90 trials
per method.

\begin{table*}[t]
    \noindent
    \begin{minipage}[t]{0.56\linewidth}
    \centering
    \small
    \setlength{\tabcolsep}{2.5pt}
    \captionsetup{type=table}
    \caption{\textbf{Tube-insertion results.}
    Each row contains 15 trials. $n_j$ counts trials with exactly $j$
    completed insertions; $\mathrm{SR}_{\geq2}$ is the primary rate and
    $\mathrm{SR}_3$ is the stricter rate (\%). The score counts all inserted
    tubes, with a maximum of 45.}
    \label{tab:real_world_insertion}
    \begin{tabular*}{\linewidth}{@{\extracolsep{\fill}}llrrrrrrr@{}}
        \toprule
        Condition & Method & $n_0$ & $n_1$ & $n_2$ & $n_3$
        & $\mathrm{SR}_{\geq2}$ & $\mathrm{SR}_3$ & Score \\
        \midrule
        Original & Fast-WAM & 8 & 4 & 2 & 1 & 20.0 & 6.7 & 11/45 \\
        & Fast-WAM-IDM & 5 & 5 & 1 & 4 & 33.3 & 26.7 & 19/45 \\
        & PAD & 0 & 4 & 6 & 5 & 73.3 & 33.3 & 31/45 \\
        \midrule
        Background & Fast-WAM & 15 & 0 & 0 & 0 & 0.0 & 0.0 & 0/45 \\
        & Fast-WAM-IDM & 6 & 9 & 0 & 0 & 0.0 & 0.0 & 9/45 \\
        & PAD & 1 & 9 & 5 & 0 & 33.3 & 0.0 & 19/45 \\
        \midrule
        Lighting & Fast-WAM & 15 & 0 & 0 & 0 & 0.0 & 0.0 & 0/45 \\
        & Fast-WAM-IDM & 9 & 6 & 0 & 0 & 0.0 & 0.0 & 6/45 \\
        & PAD & 5 & 6 & 2 & 2 & 26.7 & 13.3 & 16/45 \\
        \bottomrule
    \end{tabular*}
    \end{minipage}\hfill
    \begin{minipage}[t]{0.40\linewidth}
    \centering
    \small
    \setlength{\tabcolsep}{3pt}
    \captionsetup{type=table}
    \caption{\textbf{Insertion success counts by position.}
    Each pair gives $(n_{\geq2},n_3)$ out of five trials.
    P1, P2, and P3 denote the near, middle, and far recorded rack positions.}
    \label{tab:real_world_insertion_positions}
    \begin{tabular*}{\linewidth}{@{\extracolsep{\fill}}llccc@{}}
        \toprule
        Condition & Method & P1 & P2 & P3 \\
        \midrule
        Original & Fast-WAM & (1,1) & (1,0) & (1,0) \\
        & Fast-WAM-IDM & (2,1) & (2,2) & (1,1) \\
        & PAD & (4,2) & (4,2) & (3,1) \\
        \midrule
        Background & Fast-WAM & (0,0) & (0,0) & (0,0) \\
        & Fast-WAM-IDM & (0,0) & (0,0) & (0,0) \\
        & PAD & (2,0) & (1,0) & (2,0) \\
        \midrule
        Lighting & Fast-WAM & (0,0) & (0,0) & (0,0) \\
        & Fast-WAM-IDM & (0,0) & (0,0) & (0,0) \\
        & PAD & (1,1) & (2,1) & (1,0) \\
        \bottomrule
    \end{tabular*}
    \end{minipage}
\end{table*}

\newpage
\subsection{Success and Partial-Completion Scores}


\paragraph{Primary and stricter criteria.}
For sequential tube insertion, we report completion of at least two insertions ($\mathrm{SR}_{\geq 2}$) as the primary criterion and all-three completion ($\mathrm{SR}_{3}$) as a stricter criterion.
Let $k_i\in\{0,1,2,3\}$ be the number of tubes inserted in trial $i$.
For each method and condition, $N=15$, and the two~rates~are
\begingroup\small
\begin{equation}
  \mathrm{SR}_{\geq 2} = \frac{100}{N}\sum_{i=1}^{N} \mathbf{1}[k_i\geq 2],\;
  \mathrm{SR}_{3} = \frac{100}{N}\sum_{i=1}^{N} \mathbf{1}[k_i=3].
\label{eq:real_world_insertion_success}
\end{equation}
\endgroup
Drawer success requires all four stages, including closure.
Figure~\ref{fig:real_world} uses $\mathrm{SR}_{\geq 2}$ for insertion
and four-stage success for drawer manipulation.

\paragraph{Insertion counts and stage scores.}
The score is an evaluation metric for partial completion:
each completed tube insertion
or drawer stage contributes one point, giving up to three or four
points per trial, respectively.
We sum these points over the 15 trials for each method and condition.
The maximum scores are therefore 45 for tube insertion and 60 for
drawer manipulation.

\paragraph{Aggregation across tasks and conditions.}
The overall real-world rate pools the six task--condition groups,
each containing 15 trials per method, using the respective task criteria.
This equals the unweighted mean of the six group rates.
Fast-WAM, Fast-WAM-IDM, and PAD complete 3, 5, and 20 insertion trials
under the primary criterion and 3, 8, and 22 drawer trials, respectively.
Their overall rates are therefore $6/90=6.7\%$, $13/90=14.4\%$,
and $42/90=46.7\%$.
Using the stricter three-insertion criterion instead gives
$4/90=4.4\%$, $12/90=13.3\%$, and $29/90=32.2\%$, respectively.

\subsection{Detailed Insertion Results}

Table~\ref{tab:real_world_insertion} reports the complete distribution
of inserted-tube counts and both success criteria.
Further analysis requiring all three insertions shows that PAD retains
higher task progress and overall success across the three conditions,
with 66 completed insertions and 15.6\% success versus 34 and 8.9\% for IDM
and 11 and 2.2\% for Fast-WAM, while demonstrating stronger visual robustness
through 13.3\% success under altered lighting versus 0\% for both baselines.

PAD completes all three insertions in five original-setting trials,
compared with four for IDM and one for Fast-WAM.
Under background changes, no method completes three insertions,
although PAD completes two in five trials.
Only PAD completes all three under altered lighting (2/15 trials, Table~\ref{tab:real_world_insertion_shift}).
Table~\ref{tab:real_world_insertion_positions} gives counts at each of the three rack positions
(five trials per method and condition).

\subsection{Detailed Drawer Progress}

PAD completes 45, 46, and 39 of 60 possible stages under the original,
background, and lighting conditions, respectively, compared with
24, 20, and 17 for IDM and 34, 25, and 2 for Fast-WAM.
Under background changes, PAD unlocks and opens the drawer in all 15 trials,
then places the tube and closes the drawer in eight.
Under altered lighting, it unlocks in all 15 trials, opens the drawer in 11,
places the tube in eight, and closes the drawer in five.
Tables~\ref{tab:real_world_drawer_stages} and~\ref{tab:real_world_drawer_shift}
give the stage counts and success rates for all three methods.

\begin{table}[!htb]
    \centering
    \small
    \setlength{\tabcolsep}{1.8pt}
    \caption{\textbf{Drawer manipulation by stage.}
    Each entry counts how many of the 15 trials completed that stage,
    including trials that went on to complete later stages.}
    \label{tab:real_world_drawer_stages}
    \begin{tabular*}{\linewidth}{@{\extracolsep{\fill}}llrrrr@{}}
        \toprule
        Condition & Method & Unlock & \shortstack[r]{Open\\drawer} & \shortstack[r]{Place tube\\inside} & \shortstack[r]{Close\\drawer} \\
        \midrule
        Original & Fast-WAM & 14 & 14 & 3 & 3 \\
        & Fast-WAM-IDM & 7 & 7 & 5 & 5 \\
        & PAD & 14 & 13 & 9 & 9 \\
        \midrule
        Background & Fast-WAM & 13 & 12 & 0 & 0 \\
        & Fast-WAM-IDM & 8 & 8 & 2 & 2 \\
        & PAD & 15 & 15 & 8 & 8 \\
        \midrule
        Lighting & Fast-WAM & 1 & 1 & 0 & 0 \\
        & Fast-WAM-IDM & 10 & 5 & 1 & 1 \\
        & PAD & 15 & 11 & 8 & 5 \\
        \bottomrule
    \end{tabular*}
\end{table}

\onecolumn
\begin{table}[H]
    \centering
    \setlength{\tabcolsep}{7pt}
    \renewcommand{\arraystretch}{1.2}
    \caption{\textbf{Sequential tube insertion under visual changes.}
    For each method and setting, the three success rates (SR) give the percentages of all 15 trials
    that completed at least one, two, or three insertions, respectively. $\Delta$ is the perturbed rate
    minus the original rate, in percentage points (pp), calculated from the counts
    in Table~\ref{tab:real_world_insertion} before rounding.}
    \label{tab:real_world_insertion_shift}
    \begin{tabularx}{\linewidth}{lp{0.16\linewidth}*{5}{>{\raggedleft\arraybackslash}X}}
        \toprule
        & & \multicolumn{1}{c}{Original} & \multicolumn{2}{c}{Background change}
            & \multicolumn{2}{c}{Lighting change} \\
        \cmidrule(lr){3-3}\cmidrule(lr){4-5}\cmidrule(lr){6-7}
        Method & Stage & SR (\%) & SR (\%) & $\Delta$ (pp) & SR (\%) & $\Delta$ (pp) \\
        \midrule
        Fast-WAM & First tube  & 46.7 & 0.0 & $-46.7$ & 0.0 & $-46.7$ \\
                 & Second tube & 20.0 & 0.0 & $-20.0$ & 0.0 & $-20.0$ \\
                 & Third tube  &  6.7 & 0.0 &  $-6.7$ & 0.0 &  $-6.7$ \\
        \addlinespace[3pt]
        Fast-WAM-IDM & First tube  & 66.7 & 60.0 &  $-6.7$ & 40.0 & $-26.7$ \\
                     & Second tube & 33.3 &  0.0 & $-33.3$ &  0.0 & $-33.3$ \\
                     & Third tube  & 26.7 &  0.0 & $-26.7$ &  0.0 & $-26.7$ \\
        \addlinespace[3pt]
        \rowcolor{black!6}
        \textbf{PAD} & First tube  & 100.0 & 93.3 &  $-6.7$ & 66.7 & $-33.3$ \\
        \rowcolor{black!6}
                     & Second tube &  73.3 & 33.3 & $-40.0$ & 26.7 & $-46.7$ \\
        \rowcolor{black!6}
                     & Third tube  &  33.3 &  0.0 & $-33.3$ & 13.3 & $-20.0$ \\
        \bottomrule
    \end{tabularx}
    \par\smallskip
    \begin{minipage}{\textwidth}
        \small
        PAD leads both baselines in eight of nine comparisons, tying only on the third tube
        with the changed background (all 0\%). On the second tube, both IDM (originally 33.3\%)
        and Fast-WAM (20.0\%) collapse to 0\% under visual shifts, whereas PAD (originally 73.3\%)
        retains 33.3\% success with the changed background and 26.7\% under altered lighting.
    \end{minipage}
\end{table}

\bigskip
\begin{table}[H]
    \centering
    \setlength{\tabcolsep}{7pt}
    \renewcommand{\arraystretch}{1.2}
    \caption{\textbf{Drawer manipulation under visual changes.}
    The success rate (SR) is the percentage of all 15 trials per method and setting
    that completed the indicated stage, including trials that progressed further.
    $\Delta$ is the perturbed rate minus the original rate, in percentage points (pp),
    calculated from the counts in Table~\ref{tab:real_world_drawer_stages} before rounding.}
    \label{tab:real_world_drawer_shift}
    \begin{tabularx}{\linewidth}{lp{0.16\linewidth}*{5}{>{\raggedleft\arraybackslash}X}}
        \toprule
        & & \multicolumn{1}{c}{Original} & \multicolumn{2}{c}{Background change}
            & \multicolumn{2}{c}{Lighting change} \\
        \cmidrule(lr){3-3}\cmidrule(lr){4-5}\cmidrule(lr){6-7}
        Method & Stage & SR (\%) & SR (\%) & $\Delta$ (pp) & SR (\%) & $\Delta$ (pp) \\
        \midrule
        Fast-WAM & Unlock            & 93.3 & 86.7 &  $-6.7$ & 6.7 & $-86.7$ \\
                 & Open drawer       & 93.3 & 80.0 & $-13.3$ & 6.7 & $-86.7$ \\
                 & Place tube inside & 20.0 &  0.0 & $-20.0$ & 0.0 & $-20.0$ \\
                 & Close drawer      & 20.0 &  0.0 & $-20.0$ & 0.0 & $-20.0$ \\
        \addlinespace[3pt]
        Fast-WAM-IDM & Unlock            & 46.7 & 53.3 &  $+6.7$ & 66.7 & $+20.0$ \\
                     & Open drawer       & 46.7 & 53.3 &  $+6.7$ & 33.3 & $-13.3$ \\
                     & Place tube inside & 33.3 & 13.3 & $-20.0$ &  6.7 & $-26.7$ \\
                     & Close drawer      & 33.3 & 13.3 & $-20.0$ &  6.7 & $-26.7$ \\
        \addlinespace[3pt]
        \rowcolor{black!6}
        \textbf{PAD} & Unlock            & 93.3 & 100.0 &  $+6.7$ & 100.0 &  $+6.7$ \\
        \rowcolor{black!6}
                     & Open drawer       & 86.7 & 100.0 & $+13.3$ &  73.3 & $-13.3$ \\
        \rowcolor{black!6}
                     & Place tube inside & 60.0 &  53.3 &  $-6.7$ &  53.3 &  $-6.7$ \\
        \rowcolor{black!6}
                     & Close drawer      & 60.0 &  53.3 &  $-6.7$ &  33.3 & $-26.7$ \\
        \bottomrule
    \end{tabularx}
    \par\smallskip
    \begin{minipage}{\textwidth}
        \small
        PAD reaches each drawer stage more often than either baseline under both visual changes. With the changed background, PAD places the tube and closes the drawer in 8/15 trials, versus 2/15 for IDM and 0/15 for Fast-WAM. Under altered lighting, PAD still completes 5/15 trials (33.3\%)---matching IDM's unperturbed performance---whereas IDM drops to 1/15 (6.7\%) and Fast-WAM to 0/15.
    \end{minipage}
\end{table}

%% file: main.bib
@misc{fast_wam_2026,
      title={Fast-WAM: Do World Action Models Need Test-time Future Imagination?}, 
      author={Tianyuan Yuan and Zibin Dong and Yicheng Liu and Hang Zhao},
      year={2026},
      eprint={2603.16666},
      archivePrefix={arXiv},
      primaryClass={cs.CV},
      url={https://arxiv.org/abs/2603.16666}, 
}

@misc{sants_2026,
      title={SANTS: A State-Adaptive Scheduler for World Action Models}, 
      author={Yirui Sun and Guangyu Zhuge and Keliang Liu and Jie Gu and Shiqin Dai and Xinyu Bing and Zhongxue Gan and Chunxu Tian},
      year={2026},
      eprint={2605.27947},
      archivePrefix={arXiv},
      primaryClass={cs.RO},
      url={https://arxiv.org/abs/2605.27947}, 
}

@misc{adawam_2026,
      title={Dreaming when Necessary: Advancing World Action Models with Adaptive Multi-Modal Reasoning}, 
      author={Yinzhou Tang and Jingbo Xu and Yu Shang and Zihao Song and Chen Gao and Wei Wu and Yong Li},
      year={2026},
      eprint={2606.07089},
      archivePrefix={arXiv},
      primaryClass={cs.RO},
      url={https://arxiv.org/abs/2606.07089}, 
}

@misc{harmowam_2026,
      title={HarmoWAM: Harmonizing Generalizable and Precise Manipulation via Adaptive World Action Models}, 
      author={Qiuxuan Feng and Jiale Yu and Jiaming Liu and Yueru Jia and Zhuangzhe Wu and Hao Chen and Zezhong Qian and Shuo Gu and Peng Jia and Siwei Ma and Shanghang Zhang},
      year={2026},
      eprint={2605.10942},
      archivePrefix={arXiv},
      primaryClass={cs.RO},
      url={https://arxiv.org/abs/2605.10942}, 
}

@misc{d3p_2025,
      title={D3P: Dynamic Denoising Diffusion Policy via Reinforcement Learning}, 
      author={Shu-Ang Yu and Feng Gao and Yi Wu and Chao Yu and Yu Wang},
      year={2025},
      eprint={2508.06804},
      archivePrefix={arXiv},
      primaryClass={cs.RO},
      url={https://arxiv.org/abs/2508.06804}, 
}

@misc{aha_wam_2026,
      title={AHA-WAM:Asynchronous Horizon-Adaptive World-Action Modeling with Observation-Guided Context Routing}, 
      author={Jisong Cai and Long Ling and Shiwei Chu and Zhongshan Liu and Jiayue Kang and Zhixuan Liang and Wenjie Xu and Yinan Mao and Weinan Zhang and Xiaokang Yang and Ru Ying and Ran Zheng and Yao Mu},
      year={2026},
      eprint={2606.09811},
      archivePrefix={arXiv},
      primaryClass={cs.RO},
      url={https://arxiv.org/abs/2606.09811}, 
}

@misc{when_to_plan_2026,
      title={When to Plan: Learning to Select Between Reactive Control and Deliberative Planning}, 
      author={Adam Labiosa and Josiah P. Hanna},
      year={2026},
      eprint={2607.16421},
      archivePrefix={arXiv},
      primaryClass={cs.AI},
      url={https://arxiv.org/abs/2607.16421}, 
}

@misc{dreamzero_2026,
      title={World Action Models are Zero-shot Policies}, 
      author={Seonghyeon Ye and Yunhao Ge and Kaiyuan Zheng and Shenyuan Gao and Sihyun Yu and George Kurian and Suneel Indupuru and You Liang Tan and Chuning Zhu and Jiannan Xiang and Ayaan Malik and Kyungmin Lee and William Liang and Nadun Ranawaka and Jiasheng Gu and Yinzhen Xu and Guanzhi Wang and Fengyuan Hu and Avnish Narayan and Johan Bjorck and Jing Wang and Gwanghyun Kim and Dantong Niu and Ruijie Zheng and Yuqi Xie and Jimmy Wu and Qi Wang and Ryan Julian and Danfei Xu and Yilun Du and Yevgen Chebotar and Scott Reed and Jan Kautz and Yuke Zhu and Linxi "Jim" Fan and Joel Jang},
      year={2026},
      eprint={2602.15922},
      archivePrefix={arXiv},
      primaryClass={cs.RO},
      url={https://arxiv.org/abs/2602.15922}, 
}

@misc{motus_2025,
      title={Motus: A Unified Latent Action World Model}, 
      author={Hongzhe Bi and Hengkai Tan and Shenghao Xie and Zeyuan Wang and Shuhe Huang and Haitian Liu and Ruowen Zhao and Yao Feng and Chendong Xiang and Yinze Rong and Hongyan Zhao and Hanyu Liu and Zhizhong Su and Lei Ma and Hang Su and Jun Zhu},
      year={2025},
      eprint={2512.13030},
      archivePrefix={arXiv},
      primaryClass={cs.CV},
      url={https://arxiv.org/abs/2512.13030}, 
}

@misc{gigaworld_policy_2026,
      title={GigaWorld-Policy: An Efficient Action-Centered World--Action Model}, 
      author={Angen Ye and Boyuan Wang and Chaojun Ni and Guan Huang and Guosheng Zhao and Hao Li and Hengtao Li and Jie Li and Jindi Lv and Jingyu Liu and Min Cao and Peng Li and Qiuping Deng and Wenjun Mei and Xiaofeng Wang and Xinze Chen and Xinyu Zhou and Yang Wang and Yifan Chang and Yifan Li and Yukun Zhou and Yun Ye and Zhichao Liu and Zheng Zhu},
      year={2026},
      eprint={2603.17240},
      archivePrefix={arXiv},
      primaryClass={cs.CV},
      url={https://arxiv.org/abs/2603.17240}, 
}

@misc{glancewam_2026,
      title={GlanceWAM: Sparse Test-Time Imagination for World-Action Models}, 
      author={Linhan Wang and Zijian An and Mingyuan Zhang and Chen Dai and Yi Xu and Can Cui and Jiayan Wang and Zichong Yang and Yinlin Chen and Lifeng Zhou and Chang-Tien Lu},
      year={2026},
      eprint={2608.23927},
      archivePrefix={arXiv},
      primaryClass={cs.CV},
      url={https://arxiv.org/abs/2608.23927}, 
}

@misc{rift_2026,
      title={Keep the Future, Drop the Rollout: RIFT for World Action Models}, 
      author={Chushan Zhang and Jinguang Tong and Xuesong Li and Yikai Wang and Hongdong Li},
      year={2026},
      eprint={2608.11521},
      archivePrefix={arXiv},
      primaryClass={cs.RO},
      url={https://arxiv.org/abs/2608.11521}, 
}

@misc{faster_wam_dot_2026,
      title={Faster-WAM: Do World Action Models Need Deep Action Modules?}, 
      author={Liheng Ma and Rui Heng Yang and Amin Abyaneh and George Z. Xue and Behnam Rahmati and Mateo Clemente and Ziwen Hu and Anlin Chen and Tongtong Cao and Zhanguang Zhang and Yingxue Zhang},
      year={2026},
      eprint={2608.02365},
      archivePrefix={arXiv},
      primaryClass={cs.AI},
      url={https://arxiv.org/abs/2608.02365}, 
}

@misc{faster_wam_future_2026,
      title={Faster-WAM: Efficient Inference-Time Future Conditioning for Robust World Action Models}, 
      author={Weiheng Zhao and Haoyi Jiang and Xin Shi and Liu Liu and Fan Huang and Zhizhong Su and Wei Sui and Xinggang Wang},
      year={2026},
      eprint={2608.04404},
      archivePrefix={arXiv},
      primaryClass={cs.CV},
      url={https://arxiv.org/abs/2608.04404}, 
}

@misc{st_wam_2026,
      title={ST-WAM: Semantic-Temporal World Action Model for Robust Manipulation under Visual Distribution Shifts}, 
      author={Mingxin Wang and Bin Hu and Bin Qian and Kaitao Jiang and Haoning Wu and Feng Yan and Bowen Jing and Ruiyang Hao and Enyi Wang and Kangning Niu and Yandan Yang and Mu Xu and Yan Wang and Houde Liu and Tianlun Li},
      year={2026},
      eprint={2607.28993},
      archivePrefix={arXiv},
      primaryClass={cs.RO},
      url={https://arxiv.org/abs/2607.28993}, 
}

@misc{robust_wam_2026,
      title={Robust-WAM: Bridging Generative Pretraining and Semantic Foresight in World-Action Models}, 
      author={Haodong Yan and Junfeng Li and Junjie He and Zhide Zhong and MingMing Yu and Wenxuan Song and Jiaguan Zhu and Yangyang Zheng and Yuqiao Du and Jiadi You and Yingjie Cai and Xu Yan and Guanyi Zhao and Bingbing Liu and Haoang Li},
      year={2026},
      eprint={2608.05903},
      archivePrefix={arXiv},
      primaryClass={cs.CV},
      url={https://arxiv.org/abs/2608.05903}, 
}

@misc{c3ache_2026,
      title={C$^3$ache: Accelerating World Action Models with Cross Inference Chunk Cache}, 
      author={Weisen Zhao and Lam Nguyen and Zhicong Lu and Yuzhang Shang},
      year={2026},
      eprint={2606.08962},
      archivePrefix={arXiv},
      primaryClass={cs.LG},
      url={https://arxiv.org/abs/2606.08962}, 
}

@misc{lingbot_va_2026,
      title={Causal World Modeling for Robot Control}, 
      author={Lin Li and Qihang Zhang and Yiming Luo and Shuai Yang and Ruilin Wang and Fei Han and Mingrui Yu and Zelin Gao and Nan Xue and Xing Zhu and Yujun Shen and Yinghao Xu},
      year={2026},
      eprint={2601.21998},
      archivePrefix={arXiv},
      primaryClass={cs.CV},
      url={https://arxiv.org/abs/2601.21998}, 
}

@misc{lora2021,
      title={LoRA: Low-Rank Adaptation of Large Language Models}, 
      author={Edward J. Hu and Yelong Shen and Phillip Wallis and Zeyuan Allen-Zhu and Yuanzhi Li and Shean Wang and Lu Wang and Weizhu Chen},
      year={2021},
      eprint={2106.09685},
      archivePrefix={arXiv},
      primaryClass={cs.CL},
      url={https://arxiv.org/abs/2106.09685}, 
}

@misc{ppo2017,
      title={Proximal Policy Optimization Algorithms}, 
      author={John Schulman and Filip Wolski and Prafulla Dhariwal and Alec Radford and Oleg Klimov},
      year={2017},
      eprint={1707.06347},
      archivePrefix={arXiv},
      primaryClass={cs.LG},
      url={https://arxiv.org/abs/1707.06347}, 
}

@misc{gae2015,
      title={High-Dimensional Continuous Control Using Generalized Advantage Estimation}, 
      author={John Schulman and Philipp Moritz and Sergey Levine and Michael Jordan and Pieter Abbeel},
      year={2018},
      eprint={1506.02438},
      archivePrefix={arXiv},
      primaryClass={cs.LG},
      url={https://arxiv.org/abs/1506.02438}, 
}

@misc{pirl2025,
      title={$\pi_\texttt{RL}$: Online RL Fine-tuning for Flow-based Vision-Language-Action Models}, 
      author={Kang Chen and Zhihao Liu and Tonghe Zhang and Zhen Guo and Si Xu and Hao Lin and Hongzhi Zang and Xiang Li and Quanlu Zhang and Zhaofei Yu and Guoliang Fan and Tiejun Huang and Yu Wang and Chao Yu},
      year={2026},
      eprint={2510.25889},
      archivePrefix={arXiv},
      primaryClass={cs.LG},
      url={https://arxiv.org/abs/2510.25889}, 
}

@misc{flowmatching2022,
      title={Flow Matching for Generative Modeling}, 
      author={Yaron Lipman and Ricky T. Q. Chen and Heli Ben-Hamu and Maximilian Nickel and Matt Le},
      year={2023},
      eprint={2210.02747},
      archivePrefix={arXiv},
      primaryClass={cs.LG},
      url={https://arxiv.org/abs/2210.02747}, 
}

@misc{pi052025,
      title={$\pi_{0.5}$: a Vision-Language-Action Model with Open-World Generalization}, 
      author={Physical Intelligence and Kevin Black and Noah Brown and James Darpinian and Karan Dhabalia and Danny Driess and Adnan Esmail and Michael Equi and Chelsea Finn and Niccolo Fusai and Manuel Y. Galliker and Dibya Ghosh and Lachy Groom and Karol Hausman and Brian Ichter and Szymon Jakubczak and Tim Jones and Liyiming Ke and Devin LeBlanc and Sergey Levine and Adrian Li-Bell and Mohith Mothukuri and Suraj Nair and Karl Pertsch and Allen Z. Ren and Lucy Xiaoyang Shi and Laura Smith and Jost Tobias Springenberg and Kyle Stachowicz and James Tanner and Quan Vuong and Homer Walke and Anna Walling and Haohuan Wang and Lili Yu and Ury Zhilinsky},
      year={2025},
      eprint={2504.16054},
      archivePrefix={arXiv},
      primaryClass={cs.LG},
      url={https://arxiv.org/abs/2504.16054}, 
}

@misc{ems_2026,
      title={Fast and Accurate: An Adaptive VLA Inference Framework through Environment-aware Model Selection}, 
      author={Yuewei Sun and Lang Qin and Zechuan Tian and Jingwen Li and Guiqin Wang and Shengzeng Huo and Wenxin Ren and Tao Fang and Xiaochen Zhang and Guanqing Deng and Xiang Wang and Xiaowen Dong and Qinghai Guo and Yuxin Ma},
      year={2026},
      eprint={2608.06434},
      archivePrefix={arXiv},
      primaryClass={cs.RO},
      url={https://arxiv.org/abs/2608.06434}, 
}

@misc{awe2023,
      title={Waypoint-Based Imitation Learning for Robotic Manipulation}, 
      author={Lucy Xiaoyang Shi and Archit Sharma and Tony Z. Zhao and Chelsea Finn},
      year={2023},
      eprint={2307.14326},
      archivePrefix={arXiv},
      primaryClass={cs.RO},
      url={https://arxiv.org/abs/2307.14326}, 
}

@misc{sail2025,
      title={SAIL: Faster-than-Demonstration Execution of Imitation Learning Policies}, 
      author={Nadun Ranawaka Arachchige and Zhenyang Chen and Wonsuhk Jung and Woo Chul Shin and Rohan Bansal and Pierre Barroso and Yu Hang He and Yingyang Celine Lin and Benjamin Joffe and Shreyas Kousik and Danfei Xu},
      year={2025},
      eprint={2506.11948},
      archivePrefix={arXiv},
      primaryClass={cs.RO},
      url={https://arxiv.org/abs/2506.11948}, 
}

@misc{libero2023,
      title={LIBERO: Benchmarking Knowledge Transfer for Lifelong Robot Learning}, 
      author={Bo Liu and Yifeng Zhu and Chongkai Gao and Yihao Feng and Qiang Liu and Yuke Zhu and Peter Stone},
      year={2023},
      eprint={2306.03310},
      archivePrefix={arXiv},
      primaryClass={cs.AI},
      url={https://arxiv.org/abs/2306.03310}, 
}

@misc{liberoplus2025,
      title={LIBERO-Plus: In-depth Robustness Analysis of Vision-Language-Action Models}, 
      author={Senyu Fei and Siyin Wang and Junhao Shi and Zihao Dai and Jikun Cai and Pengfang Qian and Li Ji and Xinzhe He and Shiduo Zhang and Zhaoye Fei and Jinlan Fu and Jingjing Gong and Xipeng Qiu},
      year={2025},
      eprint={2510.13626},
      archivePrefix={arXiv},
      primaryClass={cs.RO},
      url={https://arxiv.org/abs/2510.13626}, 
}

@misc{univla2025,
      title={UniVLA: Learning to Act Anywhere with Task-centric Latent Actions}, 
      author={Qingwen Bu and Yanting Yang and Jisong Cai and Shenyuan Gao and Guanghui Ren and Maoqing Yao and Ping Luo and Hongyang Li},
      year={2025},
      eprint={2505.06111},
      archivePrefix={arXiv},
      primaryClass={cs.RO},
      url={https://arxiv.org/abs/2505.06111}, 
}

@misc{openvla_oft2025,
      title={Fine-Tuning Vision-Language-Action Models: Optimizing Speed and Success}, 
      author={Moo Jin Kim and Chelsea Finn and Percy Liang},
      year={2025},
      eprint={2502.19645},
      archivePrefix={arXiv},
      primaryClass={cs.RO},
      url={https://arxiv.org/abs/2502.19645}, 
}

@misc{pi02024,
      title={$\pi_0$: A Vision-Language-Action Flow Model for General Robot Control}, 
      author={Kevin Black and Noah Brown and Danny Driess and Adnan Esmail and Michael Equi and Chelsea Finn and Niccolo Fusai and Lachy Groom and Karol Hausman and Brian Ichter and Szymon Jakubczak and Tim Jones and Liyiming Ke and Sergey Levine and Adrian Li-Bell and Mohith Mothukuri and Suraj Nair and Karl Pertsch and Lucy Xiaoyang Shi and James Tanner and Quan Vuong and Anna Walling and Haohuan Wang and Ury Zhilinsky},
      year={2026},
      eprint={2410.24164},
      archivePrefix={arXiv},
      primaryClass={cs.LG},
      url={https://arxiv.org/abs/2410.24164}, 
}

@misc{fast2025,
      title={FAST: Efficient Action Tokenization for Vision-Language-Action Models}, 
      author={Karl Pertsch and Kyle Stachowicz and Brian Ichter and Danny Driess and Suraj Nair and Quan Vuong and Oier Mees and Chelsea Finn and Sergey Levine},
      year={2025},
      eprint={2501.09747},
      archivePrefix={arXiv},
      primaryClass={cs.RO},
      url={https://arxiv.org/abs/2501.09747}, 
}

@misc{worldvla2025,
      title={WorldVLA: Towards Autoregressive Action World Model}, 
      author={Jun Cen and Chaohui Yu and Hangjie Yuan and Yuming Jiang and Siteng Huang and Jiayan Guo and Xin Li and Yibing Song and Hao Luo and Fan Wang and Deli Zhao and Hao Chen},
      year={2025},
      eprint={2506.21539},
      archivePrefix={arXiv},
      primaryClass={cs.RO},
      url={https://arxiv.org/abs/2506.21539}, 
}

@misc{oa_wam_2026,
      title={OA-WAM: Object-Addressable World Action Model for Robust Robot Manipulation}, 
      author={Yushan Liu and Peibo Sun and Shoujie Li and Yifan Xie and Lingfeng Zhang and Xintao Chao and Shiyuan Dong and Fang Chen and Xiao-Ping Zhang and Wenbo Ding},
      year={2026},
      eprint={2605.06481},
      archivePrefix={arXiv},
      primaryClass={cs.RO},
      url={https://arxiv.org/abs/2605.06481}, 
}

@misc{onewm_2026,
      title={Can World and Action Modeling Benefit Each Other under Unified Causal Training?}, 
      author={Yue Su and Bokai Lin and Xinkai Wang and Chubin Zhang and Xiangnan Wu and Kuan Zhang and Weiyang Jin and Jiwen Yu and Yiming Li and Cewu Lu and Lixin Yang and Xihui Liu},
      year={2026},
      eprint={2610.21095},
      archivePrefix={arXiv},
      primaryClass={cs.CV},
      url={https://arxiv.org/abs/2610.21095}, 
}

@misc{vampo,
      title={VAMPO: Policy Optimization for Improving Visual Dynamics in Video Action Models}, 
      author={Zirui Ge and Pengxiang Ding and Baohua Yin and Qishen Wang and Zhiyong Xie and Yemin Wang and Jinbo Wang and Hengtao Li and Runze Suo and Wenxuan Song and Han Zhao and Shangke Lyu and Zhaoxin Fan and Haoang Li and Ran Cheng and Cheng Chi and Huibin Ge and Yaozhi Luo and Donglin Wang},
      year={2026},
      eprint={2603.19370},
      archivePrefix={arXiv},
      primaryClass={cs.RO},
      url={https://arxiv.org/abs/2603.19370}, 
}
